\documentclass[10pt,twocolumn,letterpaper]{article}

\usepackage[pagenumbers]{cvpr}

\usepackage{float}
\usepackage[skins]{tcolorbox}
\newcommand{\tablefont}{\fontsize{9pt}{10.5pt}\selectfont}
\AddToHook{env/tabular/begin}{\tablefont}
\AddToHook{env/tabular*/begin}{\tablefont}
\newlength{\fittabA}\newlength{\fittabB}\newlength{\fittabW}\newlength{\fittabE}
\newcommand{\tabgroup}[2]{\multicolumn{#1}{@{\hspace{\fittabE}}l}{#2}}
\NewDocumentEnvironment{fittabular}{O{\linewidth} m +b}{%
  \setlength{\fittabW}{#1}%
  \sbox0{\setlength{\tabcolsep}{0pt}\begin{tabular}{>{\hspace{\dimexpr\fittabE-\tabcolsep\relax}}#2}#3\end{tabular}}\setlength{\fittabA}{\wd0}%
  \sbox0{\setlength{\tabcolsep}{10pt}\begin{tabular}{>{\hspace{\dimexpr\fittabE-\tabcolsep\relax}}#2}#3\end{tabular}}\setlength{\fittabB}{\wd0}%
  \setlength{\tabcolsep}{\fpeval{10*(\fittabW-\fittabA)/(\fittabB-\fittabA)}pt}%
  \begin{tabular}{>{\hspace{\dimexpr\fittabE-\tabcolsep\relax}}#2}#3\end{tabular}}{}

\usepackage{colortbl}
\definecolor{paperblue}{HTML}{2F6CB0}
\usepackage{pifont}
\newcommand{\yes}{\textcolor{teal}{\ding{51}}}
\newcommand{\no}{\textcolor{black!35}{\ding{55}}}
\usepackage{multirow}
\usepackage{makecell}
\usepackage{siunitx}
\newcommand{\gainsup}[2][cvprred]{{\scriptsize\textcolor{#1}{$^{#2}$}}}
\newcommand{\gain}[3][cvprred]{\hphantom{\gainsup[#1]{#3}}#2\gainsup[#1]{#3}}
\newcommand{\mlogo}[1]{\raisebox{-0.22ex}{\includegraphics[height=1.75ex]{fig/logos/#1}}\hspace{0.4em}}
\newcommand{\hcellscale}{4}
\newcommand{\hcellcap}{50}
\ExplSyntaxOn
\fp_new:N \l__hcell_rel_fp
\seq_new:N \l__hcell_parts_seq
\tl_new:N \l__hcell_places_tl
\NewDocumentCommand{\hcell}{O{} m m m}{
  \fp_set:Nn \l__hcell_rel_fp { #4 * (#2 - (#3)) / abs(#3) * 100 }
  \seq_set_split:Nnn \l__hcell_parts_seq { . } { #2 }
  \int_compare:nNnTF { \seq_count:N \l__hcell_parts_seq } > { 1 }
    { \tl_set:Ne \l__hcell_places_tl { \tl_count:e { \seq_item:Nn \l__hcell_parts_seq { 2 } } } }
    { \tl_set:Nn \l__hcell_places_tl { 0 } }
  \fp_compare:nNnTF { \l__hcell_rel_fp } > { 0 }
    {
      \use:e { \exp_not:N \cellcolor { heatblue ! \fp_eval:n { min(\l__hcell_rel_fp * \hcellscale, \hcellcap) } } }
      \gain { {#1 #2} } { \num[round-mode=places, round-precision=\l__hcell_places_tl, print-implicit-plus]{ \fp_eval:n { #2 - (#3) } } }
    }
    { \gain[gray] { {#1 #2} } { \num[round-mode=places, round-precision=\l__hcell_places_tl, print-implicit-plus]{ \fp_eval:n { #2 - (#3) } } } }
}
\ExplSyntaxOff

\makeatletter
\newcommand{\insupp}[2]{Sec.~#2 of the supplementary}
\newcommand{\compactspacing}{%
  \def\cvprsection{\@startsection{section}{1}{\z@}{-6pt}{4pt}{\large\bf}}%
  \def\cvprsubsection{\@startsection{subsection}{2}{\z@}{-6pt}{4pt}{\elvbf}}%
  \renewcommand{\paragraph}{\@startsection{paragraph}{4}{\z@}{3pt}{-1em}{\normalfont\normalsize\bfseries}}%
  \setlength{\parskip}{0pt}%
  \appto\normalsize{%
    \setlength{\abovedisplayskip}{3pt}%
    \setlength{\belowdisplayskip}{3pt}%
    \setlength{\abovedisplayshortskip}{0pt}%
    \setlength{\belowdisplayshortskip}{2pt}}%
  \normalsize
}
\makeatother

\renewcommand{\insupp}[2]{\mbox{Appendix}~\ref{#1}}

\definecolor{cvprblue}{rgb}{0.21,0.49,0.74}
\definecolor{cvprred}{RGB}{204,61,61}
\definecolor{rowblue}{RGB}{235,245,255}
\definecolor{heatblue}{RGB}{40,120,255}
\usepackage{fontawesome5}
\usepackage{marvosym}
\usepackage[pagebackref,breaklinks,colorlinks,allcolors=cvprblue]{hyperref}
\hypersetup{linkcolor=cvprred}

\def\confName{CVPR}
\def\confYear{2027}

\title{Hearing the Crowd Before It Speaks:\\
Open-Ended Social Response Generation from Videos}

\newcommand{\preprintlinks}{{\small\bfseries
  \href{https://umass-embodied-agi.github.io/Kaleido/}{\faGlobe\hspace{0.3em}Project Page}\quad
  \href{https://github.com/UMass-Embodied-AGI/Kaleido}{\faGithub\hspace{0.3em}Code}}}
\author{\large Ruiqi Yang$^{1}$\quad Qinhong Zhou$^{1\dagger}$\quad Fnu Mayank$^{1}$\quad Xing Jing$^{2}$\quad Jiaben Chen$^{1}$\\
\large Zeyuan Yang$^{1}$\quad Jianbo Shi$^{3}$\quad Chuang Gan$^{1}$\textsuperscript{\,\Letter}\\[7pt]
\normalsize $^{1}$University of Massachusetts at Amherst\quad $^{2}$Phillips Academy Andover\quad $^{3}$University of Pennsylvania\\[0.8em]
\preprintlinks
}

\begin{document}
\makeatletter
\g@addto@macro\@maketitle{%
  \vspace{-14pt}
  \begin{minipage}{\textwidth}
    \centering
    \includegraphics[width=\textwidth]{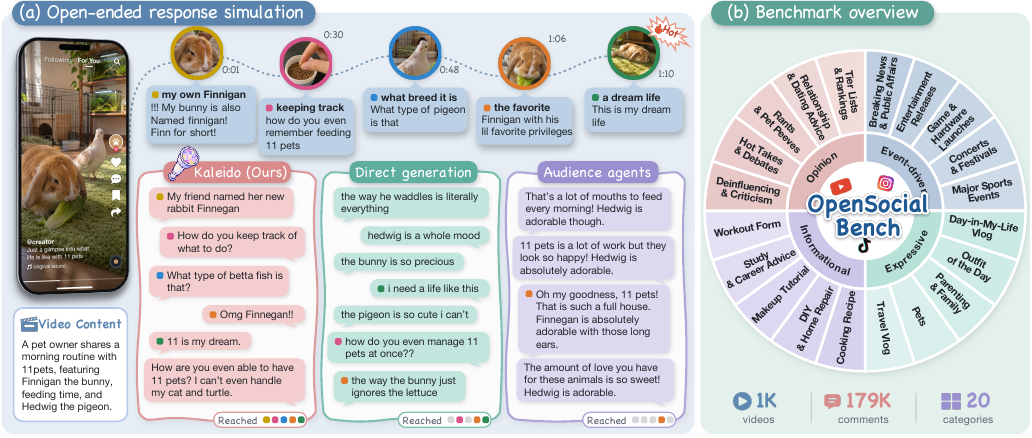}
    \vspace{-16pt}
    \captionsetup{hypcap=false}
    \captionof{figure}{\textbf{Overview.} (a) For a video of eleven pets, shown with illustrative frames, the top row shows five points that its hot (most-liked) real comments make, and each column shows the hot responses of one system, colored by point, with Gemma-4-12B prompted directly and MatrAIx~\cite{li2026matraix} as the audience agents. The Reached row marks the real points each system brings up. (b) OpenSocial-Bench spans 1,000 videos and 179K real comments in four discourse types and 20 categories.}
    \label{fig:overview}
  \end{minipage}
  \par\vspace{14pt}
  \begin{abstract}
We study open-ended social response generation: given an unpublished video, synthesizing a comment section that reflects its audience's reactions. 
The central challenge is perspective discovery. Viewers do not merely take different stances on a shared question, but often interpret the same video as different questions. Depending on which details they attend to, how they appraise underlying intentions, and which evaluative principles they invoke, viewers form distinct social interpretations before expressing specific judgments.
However, directly generating reactions from video content leaves these diverse perspectives implicit, making it difficult to ensure that they are adequately represented. To address this, we propose \textbf{Kaleido}, a training-free framework that makes these perspectives explicit through a video-grounded perspective map before generating individual comments.
From the video alone, an agent drafts what viewers may focus on, then iteratively expands this list with key points of independently sampled base-model comments, forming a perspective map. This map then guides comment generation and ranking, with writing conditioned on real comments retrieved from other videos to capture authentic audience language.
We also construct \textbf{OpenSocial-Bench}, 1,000 videos from TikTok, Instagram, and YouTube paired with 179K real comments, and evaluate a simulated comment section against real comments in semantic similarity, coverage of real points, style, and grounding in the video.
Kaleido lets an open 12B model generate the most faithful comment sections, ahead of frontier closed-source models and existing audience-agent systems.

\end{abstract}

  \par\vspace{8pt}
  \noindent\rule{0.4\columnwidth}{0.4pt}\par\vspace{3pt}
  {\footnotesize\noindent$^{\dagger}$Project lead\quad$\cdot$\quad\textsuperscript{\Letter}\,Corresponding author\par}
}
\makeatother
\maketitle
\compactspacing
\vspace{-8pt}
\section{Introduction}
\label{sec:intro}

Anticipating how an online audience will respond to a video before it is posted matters well beyond the video itself.
Creators usually receive feedback only after publication, when it is too late to revise what they post~\cite{hung2025simtube}.
Social scientists and platform designers increasingly use language models as stand-ins for groups of people, to study opinions~\cite{argyle2023out,wang2025yulan} and to preview how a community might behave~\cite{park2022social,vezhnevets2023generative,tornberg2023simulating,rossetti2024social}.
Synthetic text, in turn, is valuable only if it keeps the diversity of human responses, since model output is homogeneous~\cite{jiang2025artificial} and models trained on it lose the rare parts of the distribution~\cite{shumailov2024ai}.
All of these uses require crowd responses, yet a single model tends to return the same few averaged answers~\cite{tripto2026one}.
We therefore study open-ended social response generation: given an unpublished video, synthesize a comment section that reflects its audience's reactions (\cref{fig:overview}).
The output is not one plausible comment but a whole section, whose responses cover the perspectives of real viewers in realistic proportions and style.

The central challenge is perspective discovery.
Viewers do not merely take different stances on a shared question, but often read the same video as different questions, since the meaning a producer encodes is not the reading an audience decodes~\cite{hall2007encoding}.
Depending on which details they attend to, how they appraise the intentions behind them, and which evaluative principles they invoke, viewers form different social interpretations before they express any judgment.
Under the eleven-pet video in \cref{fig:overview}, for example, one viewer asks what breed the pigeon is, while another asks how the owner keeps track of feeding eleven pets.
The responses to a video are thus neither a fixed set of labels nor unconstrained.
The same kinds of perspectives recur across videos, but which ones appear varies from video to video.
They must therefore be discovered for each video, before any real comment exists.

\begin{figure}[t]
  \centering
  \includegraphics[width=\linewidth]{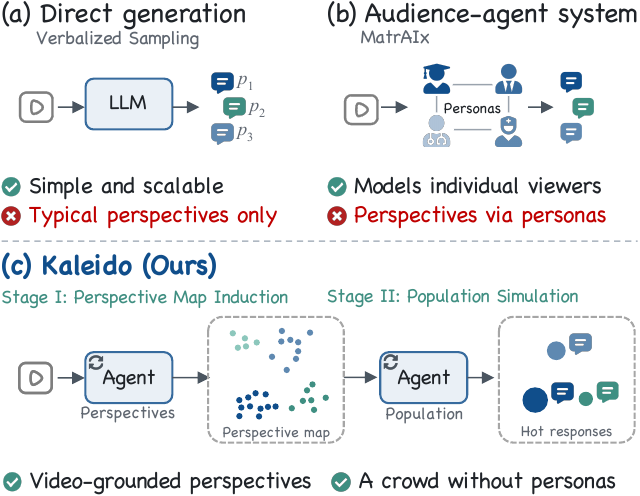}
  \vspace{-12pt}
  \caption{\textbf{Kaleido vs. direct generation and audience-agent systems.} Unlike both, Kaleido makes the perspectives explicit in a perspective map before any comment is written.}
  \label{fig:compare}
\end{figure}

Existing approaches leave these perspectives implicit (\cref{fig:compare}).
Direct generation keeps only the perspectives one model happens to sample, and aligned models collapse to a few typical answers~\cite{zhang2025verbalized}, while different models give strikingly similar ones~\cite{jiang2025artificial}, so many perspectives of a real audience never appear.
Prompting for diversity, as in Verbalized Sampling~\cite{zhang2025verbalized}, widens the range, but the aligned model still decides which perspectives to voice and keeps returning to a few.
Audience-agent systems first sample persona agents and let each respond~\cite{yang2024oasis,liu2025mosaic,li2026matraix,hung2025simtube}, so the perspectives follow from who each agent is.
Yet persona variables explain little of how people respond~\cite{hu2024quantifying}, and models that play a group tend to misrepresent and flatten it~\cite{wang2025large} or fall back on stereotypical stances~\cite {liu2024evaluating}. On OpenSocial-Bench, such systems even fall below their own backbone prompted directly (\cref{sec:main_results}).
Neither approach explicitly accounts for which perspectives a video can elicit or how common each one is, so neither can ensure they are adequately represented in the comment section.

We address this by making the perspectives explicit before any comment is written (\cref{fig:compare}c).
To this end, we propose \textbf{Kaleido}, a training-free framework built around a video-grounded perspective map.
In perspective map induction, an agent first drafts from the video alone what viewers may focus on.
It then iteratively expands this list with key points from independently sampled base-model comments, counting how many samples make it so the map records both which perspectives the video elicits and how common each one is.
Sampling from a base model rather than an instruction-tuned one keeps the rarer perspectives that aligned models drop.
Population simulation then turns each reading of the map into a group of viewers who write and like comments over a few rounds, with real comments retrieved from other videos as examples of how audiences write.
Because the perspectives are explicit, the map decides what the comment section covers and in what proportions, while the simulation voices each perspective and ranks the resulting comments by their simulated likes.

\textbf{OpenSocial-Bench}, which we build to evaluate open-ended responses, pairs 1,000 videos from TikTok, Instagram, and YouTube with 179K real comments and compares generated comment sections with real ones on semantic similarity, coverage of real points, style, and grounding in the video.
Kaleido enables the open Gemma-4-12B to generate the most faithful comment sections, outperforming frontier closed models and existing audience-agent systems and more than doubling the MAUVE of its backbone from 0.33 to 0.75.
Without any change, it also outperforms the task-specific baselines on most metrics of three established social simulation tasks: audience emotion distributions, pluralistic replies to online discussions, and opinion dynamics around public events~\cite{nguyen2026video2reaction,mundada2026evaluating,mi2026mf}.

In summary, we make three contributions.
\vspace{3pt}
\begin{itemize}
  \item We formulate open-ended social response generation, in which the response space is induced for each video rather than given, and build \textbf{OpenSocial-Bench} to evaluate it.
  \item We propose \textbf{Kaleido}, a training-free framework that induces a video-grounded perspective map and simulates a population of viewers over it.
  \item We show that \textbf{Kaleido} lets an open 12B model generate the most faithful comment sections and that it generalizes to three established social simulation tasks.
\end{itemize}

\section{Related Work}
\label{sec:related_work}

\paragraph{LLM-based social simulation.}
Language models are increasingly used to simulate people, from a single respondent conditioned on a persona or history~\cite{wu2026humanlm,argyle2023out} to societies of persona agents whose interactions produce information spread, polarization, and herd effects~\cite{park2023generative,park2022social,gao2023s,yang2024oasis,zhang2025socioverse,liu2025mosaic}.
Other systems simulate personas one by one and aggregate them~\cite{zhang2024electionsim,li2026matraix,hung2025simtube}, and population-centric work adds group agents~\cite{zhang2025ga} or a mean-field signal over individual policies~\cite{mi2026mf}.
All of them condition each response on who is simulated.
Yet commenters are a self-selected group~\cite{kim2021distorting}, and models that play a persona tend to flatten it~\cite{wang2025large}.
We instead take the response as the unit of simulation, defining each simulated group by its reading rather than a persona.

\paragraph{Audience response modeling.}
Prior work predicts responses over a space fixed in advance, such as emotion labels~\cite{nguyen2026video2reaction}, survey options~\cite{santurkar2023whose} or stance dimensions~\cite{mi2026mf}, or generates video comments scored one by one against references or engagement~\cite{ma2019livebot,sun2024vico,chen2024hotvcom}.
Diversity methods counter mode collapse~\cite{li2016diversity,zhang2025verbalized}, and pluralism benchmarks mine real viewpoints to score a single model answer~\cite{poole2026benchmarking,mundada2026evaluating}.
The closest work generates comments from aspects clustered from the real comments of each video~\cite{tripto2026one}.
In all of these, the response space is fixed in advance or read off real responses, and neither suits an unpublished video.
Yet this space is not unbounded, since discourse is organized around a limited set of interpretive packages~\cite{gamson1989media}.
We therefore induce it from the video alone as a perspective map and model the audience's response over it.
\section{Open-Ended Social Response Generation}
\label{sec:social_response_generation}

\subsection{Problem Formulation}
\label{sec:problem_formulation}

Open-ended social response generation predicts how the entire audience of a video responds, both what each viewer says and how prominent each response becomes.
Given a video $v$, the context $c$ it is posted with, such as the platform and caption, and the environment $e$, the platform rules that decide which comments viewers see~\cite{tornberg2023simulating,rossetti2024social}, the task produces
\begin{equation}
R \sim P(R \mid v, c, e), \qquad R = \{(r_i, w_i)\}_{i=1}^{N},
\end{equation}
where $r_i$ is a free-text response and $w_i$ is its prominence, such as its share of likes.
The prominence $w_i$ is not a property of a single response but emerges as viewers browse the section, like what they see and post their own.
The task thus has two stages.
The first induces the \textbf{\emph{perspective map}}, the perspectives viewers take and the share holding each.
The second simulates how these responses are posted and ranked under $e$, which sets each $w_i$.
Following Hall's encoding and decoding model~\cite{hall2007encoding}, we describe a perspective by its \textbf{\emph{focus}}, what a response is about, and its \textbf{\emph{reading}}, how it interprets or reacts to that focus.

The task is open-ended because the perspective map is not given.
Most work that simulates a population's response predicts over options fixed in advance, such as the answer choices of opinion surveys~\cite{argyle2023out,santurkar2023whose}, the vote shares of an election~\cite{zhang2024electionsim,zhang2025socioverse}, the buy and sell decisions that move a stock market~\cite{yang2026twinmarket}, or the emotion levels and attitudes of users reacting to news~\cite{gao2023s}.
The free-text responses of a real audience come with no such option list.
What an audience says differs from video to video, so the perspective map must be induced from each video, not fixed in advance.

\subsection{Data}
\label{sec:dataset}

OpenSocial-Bench pairs 1,000 short videos from TikTok, Instagram, and YouTube with their comment sections, built with the pipeline in \insupp{supp:data}{A.1}.
Open-ended evaluation needs breadth across videos and a full set of responses for each video.
For breadth, the videos cover four discourse types with five categories each and 50 videos per category, as \cref{fig:overview} shows, because the kind of response a video draws depends on its type.
For depth, each video keeps up to 200 of its most-liked comments, along with their likes and posting times, for about 179K comments in total, so both perspectives in a comment section and their prominence can be measured.
Videos are collected after their comment sections have settled, so the comments and their likes are close to their final state.
\Cref{tab:dataset_comparison} compares OpenSocial-Bench with recent video comment datasets.
Each of them lacks at least one of video engagement, comment text, feedback, or timing, and all but one are collected from a single platform, unlike OpenSocial-Bench.

\begin{table}[!h]
  \caption{\textbf{Comparison with video comment datasets.} Eng.: video engagement statistics such as views and likes. Plat.: videos from more than one platform. Text, Feed.\ and Time: whether comment text, per-comment likes or replies, and comment posting times are released. All datasets span multiple topics.}
  \label{tab:dataset_comparison}
  \centering
  \renewcommand{\tablefont}{\fontsize{7.6pt}{9pt}\selectfont}
  \setlength{\tabcolsep}{2pt}
  \renewcommand{\arraystretch}{1.1}
  \begin{tabular}{p{0.34\linewidth}*{6}{>{\centering\arraybackslash}m{\dimexpr(0.66\linewidth-14\tabcolsep)/6\relax}}}
    \toprule
    & & & & \multicolumn{3}{c}{\textbf{Comments}} \\
    \cmidrule(lr){5-7}
    \multicolumn{1}{c}{\raisebox{9pt}[0pt][0pt]{\textbf{Dataset}}} &
    \multicolumn{1}{c}{\raisebox{9pt}[0pt][0pt]{\textbf{Year}}} &
    \multicolumn{1}{c}{\raisebox{9pt}[0pt][0pt]{\textbf{Eng.}}} &
    \multicolumn{1}{c}{\raisebox{9pt}[0pt][0pt]{\textbf{Plat.}}} &
    \textbf{Text} & \makecell{\textbf{Feed.}} & \textbf{Time} \\
    \midrule
    YouNiverse~\cite{ribeiro2021youniverse} & 2021 & \yes & \no & \no & \yes & \no \\
    ViCo-20k~\cite{sun2024vico} & 2024 & \no & \no & \yes & \yes & \yes \\
    HotVCom~\cite{chen2024hotvcom} & 2024 & \yes & \no & \yes & \yes & \no \\
    MicroLens-100K~\cite{ni2023content} & 2025 & \yes & \no & \yes & \no & \no \\
    KuaiComt~\cite{zhang2025comment} & 2025 & \yes & \no & \yes & \yes & \no \\
    XS-Video~\cite{xue2026short} & 2026 & \yes & \yes & \yes & \no & \yes \\
    \rowcolor{rowblue}
    \textbf{OpenSocial-Bench} & 2026 & \yes & \yes & \yes & \yes & \yes \\
    \bottomrule
  \end{tabular}
\end{table}

\subsection{Evaluation}
\label{sec:evaluation_metrics}

OpenSocial-Bench evaluates the outputs of both stages of the task.
The final output is the comment section, the 20 simulated responses with the highest prominence $w_i$, which we compare with real responses and with the video.
A section is scored against the 40 most-liked real comments of its video, split by alternating like rank into two halves of 20, and each score is averaged over the halves.
The first stage produces the perspective map, which we compare with real viewers' perspectives.
\insupp{supp:eval}{B} gives further details on each metric and a validity analysis.

\begin{figure*}[t]
  \centering
  \includegraphics[width=\textwidth]{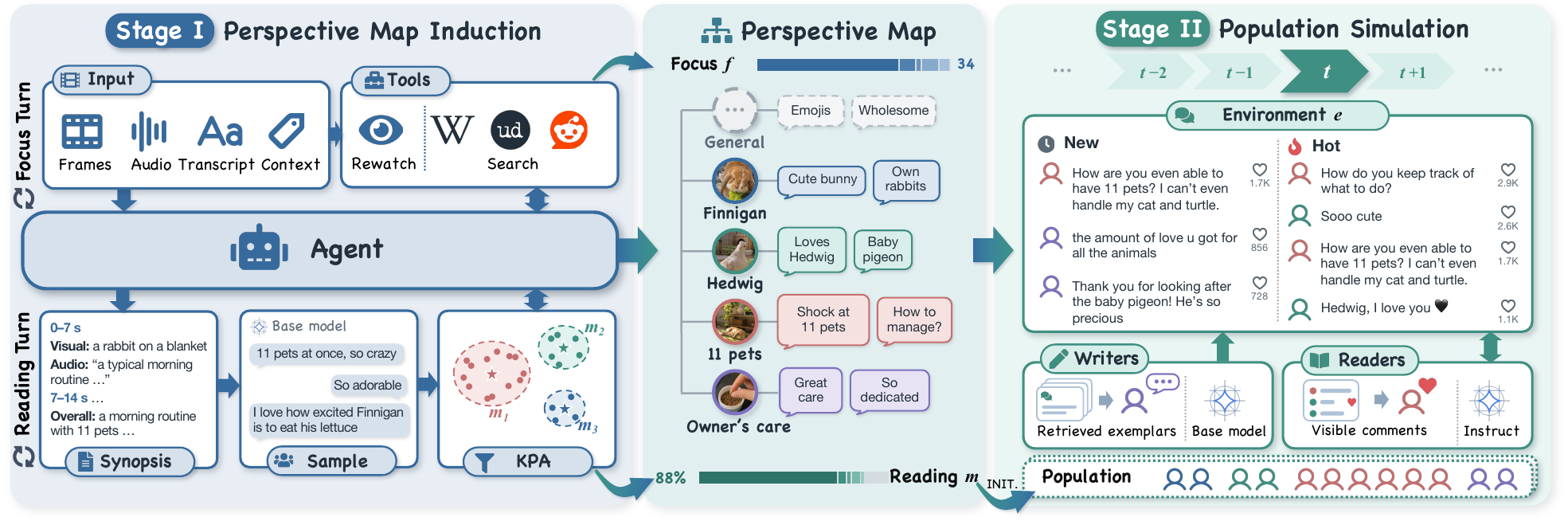}
  \vspace{-15pt}
  \caption{\textbf{Method overview.} Perspective map induction (left) alternates focus turns, where the agent drafts foci $f$ from the video and adds new ones from the samples, and reading turns, where KPA condenses base-model samples into readings $m$; in the video of \cref{fig:overview}, the bars show what each turn adds, up to 34 foci and an R@0.7 of 0.88. Population simulation (right) initializes a population from the reading counts, whose groups post and like comments in the environment $e$ over rounds $t$.}
  \label{fig:method_overview}
  \vspace{-4pt}
\end{figure*}

\paragraph{Against real responses.}
We compare a section with real responses in three aspects: how its responses are distributed, how they are written, and which points of real viewers they make.
For the distribution, ED, the energy distance~\cite{szekely2013energy}, compares a section with a real half as two samples in a text embedding space~\cite{zhang2025qwen3}, and MAUVE~\cite{pillutla2021mauve} compares all sections with all real halves over the corpus, so both reward the right share of each kind of response.
For the writing, real comments tend to be short, casual, and repetitive, with nonstandard spelling, emphatic punctuation, and emoji~\cite{brody2011cooooooooooooooollllllllllllll,eisenstein2013bad}, while LLM responses tend to be long and polished~\cite{zhu2025characterizing}, so Style compares 16 surface features in five groups, length, emoji, punctuation, casing, and register, together with distinct-2~\cite{li2016diversity}.
Coverage asks whether the section makes the points of real viewers, which free text can phrase in many ways.
Qwen3.8-27B~\cite{qwen2026qwen38} groups the real comments into points $p$, each made by $n_p$ comments, and a jury~\cite{verga2024replacing} of three small LLMs from different families, gpt-oss-20b~\cite{agarwal2025gpt}, Qwen3.5-9B~\cite{qwen2026qwen35} and Llama-3.1-8B~\cite{grattafiori2024llama}, grades by median vote whether the section makes each point, $s_p \in \{0, 0.5, 1\}$, giving ${\text{Coverage} = \sum_p n_p s_p / \sum_p n_p}$.

\paragraph{Against the video.}
Text-to-image evaluation checks a generated image against its prompt~\cite{xu2018attngan,hessel2021clipscore}, and we check a section against its video in the same way.
Unlike an image and its prompt, real comments react to the video rather than describe it, so a section should be as grounded in the video as real comments are, but not more.
With CLIP~\cite{radford2021learning}, R-Precision ranks the video among other videos of its category by its similarity to each comment, and CLIPScore takes the similarity of each comment to the video.
Each metric reports the Wasserstein-1 gap between its values over the section and over a real half, which is zero when the section is as grounded as real comments.

\paragraph{Perspective map.}
To score the perspective map alone, we compare samples drawn from it, before population simulation, with the 100 most-liked real comments of each video.
R@0.7 and Manifold~\cite{kynkaanniemi2019improved,tripto2026one} measure how many of these comments the samples reach, by embedding cosine and by embedding cluster, but not whether the samples hold them in the right shares.
Since free-text readings cannot be matched between real and sampled comments, the evaluation summarizes a reading by its stance: Qwen3.8-27B lists the foci of each video from its real comments and labels every real and sampled comment with a focus and a positive, negative, or no stance.
Focus JSD is the Jensen--Shannon divergence between the real shares $P(f)$ and the sampled shares $Q(f)$ of foci $f$, and Reading JSD compares the stance shares $P_f$ and $Q_f$ within each focus,
\begin{equation}
\text{Reading JSD} = \textstyle\sum_f P(f)\, \mathrm{JS}(P_f, Q_f).
\end{equation}

\section{Method}
\label{sec:method}

\paragraph{Overview.}
Kaleido makes the audience's perspectives explicit before any comment is written, following the two stages of \cref{sec:problem_formulation} without training, as \cref{fig:method_overview} shows.
\Cref{sec:method_s1} induces a perspective map that records which perspectives a video elicits and how common each one is.
\Cref{sec:method_s2} simulates viewers who hold these perspectives as they post and like comments in the environment $e$, which sets the prominence $w_i$ of each comment $r_i$.

\subsection{Perspective Map Induction}
\label{sec:method_s1}

Perspective map induction first lists what viewers might comment on in a video, then decides what they might say about it.
A \textbf{\emph{focus}} is what a comment is about, such as the bunny Finnigan in the eleven-pet video of \cref{fig:method_overview}, and a \textbf{\emph{reading}} is how the comment interprets or reacts to it, such as finding him cute.
For each video, the map holds the foci $f \in \mathcal{F}$ and, under each focus, a set of readings $\mathcal{M}_f$, where each reading $m \in \mathcal{M}_f$ carries the number $n_m$ of comments that take it.
All readings form $\mathcal{M} = \bigcup_{f} \mathcal{M}_f$.
The map should cover common perspectives as well as rare ones, which neither the video nor sampled comments achieve alone.
The video misses what viewers bring to it, such as praise for the owner's care, while sampled comments keep returning to the most common foci.
Kaleido therefore drafts foci from the video, fills in readings from base-model samples, which also expose missed foci, and finally keeps a compact set of readings $\mathcal{M}^\star \subseteq \mathcal{M}$ for the simulation.

\paragraph{Foci from the video.}
Before sampling any comment, the agent lists the subjects viewers may comment on, $\mathcal{F} = \{f_0, f_1, \dots\}$, where each $f_k$ with $k \geq 1$ names a concrete subject and $f_0$ collects reactions that fit none.
Many comments respond to small details or to knowledge the video takes for granted, such as a meme or a public figure.
The agent therefore drafts $\mathcal{F}$ with tools that rewatch a clip and look up an unfamiliar term as of the posting day.

\paragraph{Readings from base samples.}
Readings should come from what viewers would actually write, so we first generate many possible comments and then group them by the ideas they express.
To generate them, a base model continues a comment-section page that shows the transcript and a synopsis of the video.
We use the base model because it gives more varied reactions than its instruction-tuned version, which covers fewer foci (\cref{tab:range}).
Comments come in $J$ independent batches $\mathcal{B}_1, \dots, \mathcal{B}_J$, with $\mathcal{B} = \bigcup_j \mathcal{B}_j$, and as the page shows nothing from the map, their frequencies estimate viewer shares.
To group them, the instruction-tuned model applies key point analysis (KPA) to each batch, extracting its main ideas as readings and assigning each comment $r \in \mathcal{B}_j$ to one reading $m$, written $r \mapsto m$.

\paragraph{Growing the map.}
The map grows batch by batch, alternating a reading turn and a focus turn.
In the reading turn for $\mathcal{B}_j$, a new reading whose text embedding under $\varphi$ is close to an existing one merges into it and adds its count; otherwise it joins $\mathcal{M}_f$ under one focus $f \in \mathcal{F}$.
Counts thus accumulate as $n_m = \sum_j |\{r \in \mathcal{B}_j : r \mapsto m\}|$.
In the focus turn, the agent examines the largest groups in $\mathcal{M}_{f_0}$ and, when enough comments share an unlisted subject, adds it as a new focus and moves the matching readings under it.
Later batches thus surface rarer subjects, such as viewers counting their own pets.

\paragraph{Selecting readings.}
Selection aims to keep a manageable set of readings that represents both common and unusual reactions, because each selected reading becomes one simulated viewer group.
First, we remove the readings left in $\mathcal{M}_{f_0}$, which are generic reactions such as emoji or vague praise.
Second, we choose $G$ representative readings.
Instead of simply taking the most frequent ones, we select readings that together cover the range of sampled reactions,
\begin{equation}
\mathcal{M}^\star = \operatorname*{arg\,max}_{S \subseteq \mathcal{M},\, |S| = G} \sum_{x \in \mathcal{M} \cup \mathcal{B}} \max_{m \in S} \cos\big(\varphi(x), \varphi(m)\big),
\end{equation}
which scores a selection by how similar every reading and every sampled comment $x$ is to its closest selected reading, so a higher total means a better representation.
We maximize it greedily, one reading at a time.
Third, the selected readings keep their counts $n_m$, which set the sizes of the viewer groups.
The two sums play complementary roles: the sum over readings treats every distinct idea alike, so a rare one can still be kept, while the sum over comments lets ideas shared by many viewers weigh more.

\subsection{Population Simulation}
\label{sec:method_s2}

The perspective map tells how many viewers hold each reading, but not which comments rise to the top of the section.
On a platform, comments posted early and liked by many stay visible and attract still more likes.
Population simulation models this feedback.
Its population has one group of viewers per reading $m \in \mathcal{M}^\star$, starting from the share $\pi_m = n_m / \sum_{m' \in \mathcal{M}^\star} n_{m'}$, so one model call plays many viewers.
It runs for a few rounds $t$ with fixed weights $\alpha_t$ shared across videos, giving early comments the head start they have on a real platform.

\paragraph{Writers.}
In each round, writers post first, each from a group $m$ drawn with probability proportional to $\pi_m\, q_t(m) + \epsilon$, its share times its intent to post plus a small floor, so engaged groups keep posting while quiet ones can still join.
The base model writes the comment from the group's focus and reading.
To match how real viewers write, we retrieve the comment sections of earlier videos closest to the reading and place them on the page as exemplars.

\paragraph{Readers.}
Readers then respond to what the environment shows them, namely the most-liked and the newest comments.
Deciding what to like requires judgment, so the instruction-tuned model plays the groups in batches and states for each group which visible comments it likes and whether it still wants to post, which sets $q_{t+1}(m)$.
A like from group $m$ in round $t$ adds its round-weighted share to the prominence of the liked comment $r_i$, $w_i \leftarrow w_i + \alpha_t\, \pi_m$.
Comments liked early thus stay visible and keep gaining likes, and the final prominence orders the section.

\begin{table*}[t]
  \caption{\textbf{Open-ended social response generation on OpenSocial-Bench.} vs.\ Real Responses measures how close the simulated responses come to real ones in distribution (ED, MAUVE), in wording (Style) and in the real points they make (Coverage). vs.\ Video measures how far their grounding in the video is from that of real responses, so lower is better. Bold and underline mark the best and second-best, and superscripts show the gain of Kaleido over Direct Generation on the same backbone.}
  \label{tab:main}
  \centering
  \setlength{\tabcolsep}{6pt}
  \scalebox{0.86}{%
  \begin{tabular}{l*{6}{>{\centering\arraybackslash}m{49.5pt}}}
    \toprule
    \multirow{2}{*}[-0.45ex]{\textbf{Model / Method}} & \multicolumn{4}{c}{\textbf{vs. Real Responses}} & \multicolumn{2}{c}{\textbf{vs. Video}} \\
    \cmidrule(lr){2-5} \cmidrule(lr){6-7}
    & \textbf{ED}$\downarrow$ & \textbf{MAUVE}$\uparrow$ & \textbf{Style}$\uparrow$ & \textbf{Coverage}$\uparrow$ & \makebox[\linewidth][c]{\fontsize{8.5pt}{10pt}\selectfont\textbf{R-Prec Gap}$\downarrow$} & \makebox[\linewidth][c]{\fontsize{8.5pt}{10pt}\selectfont\textbf{CLIPScore Gap}$\downarrow$} \\
    \midrule
    \tabgroup{7}{\textbf{Models}} \\
    \mlogo{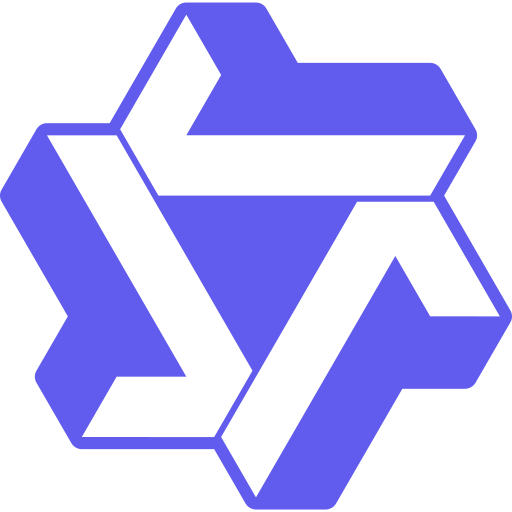}Qwen2.5-Omni-7B~\cite{xu2025qwen25omnitechnicalreport} & 0.50 & 0.08 & 0.67 & 0.11 & 1.39 & 1.86 \\
    \mlogo{qwen}Qwen3-Omni-30B~\cite{xu2025qwen3} & 0.38 & 0.25 & 0.73 & 0.23 & 1.18 & 1.56 \\
    \mlogo{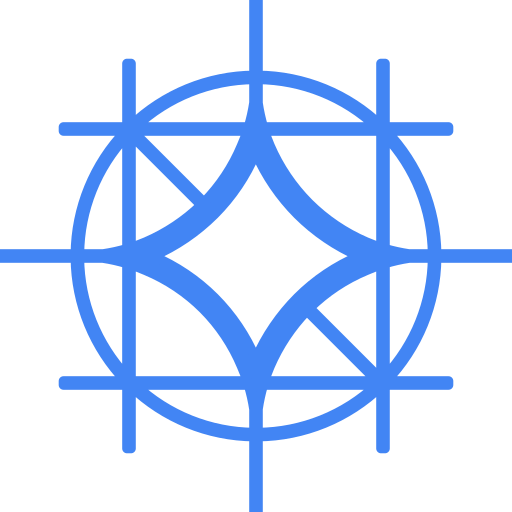}Gemma-4-E4B~\cite{team2026gemma} & 0.29 & 0.24 & 0.76 & 0.23 & 1.00 & 1.42 \\
    \mlogo{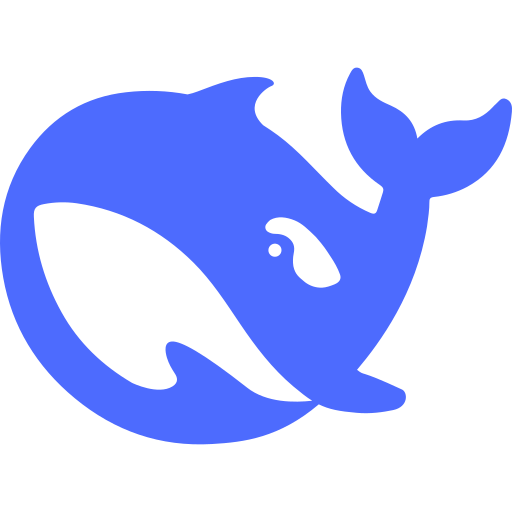}DeepSeek-V4-Flash-Vision~\cite{xu2026deepseek} & 0.23 & 0.45 & 0.80 & 0.34 & 0.94 & 1.27 \\
    \mlogo{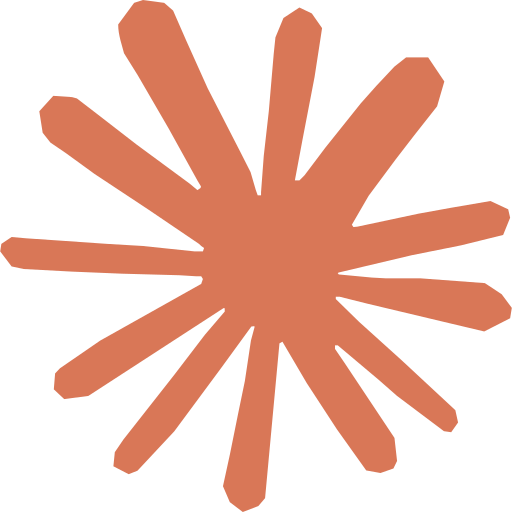}Claude Sonnet 4.6~\cite{anthropic2026sonnet46} & 0.21 & 0.48 & 0.79 & \underline{0.40} & 0.99 & 1.30 \\
    \mlogo{claude}Claude Haiku 4.5~\cite{anthropic2025haiku45} & 0.21 & 0.48 & 0.81 & 0.34 & 0.94 & 1.27 \\
    \mlogo{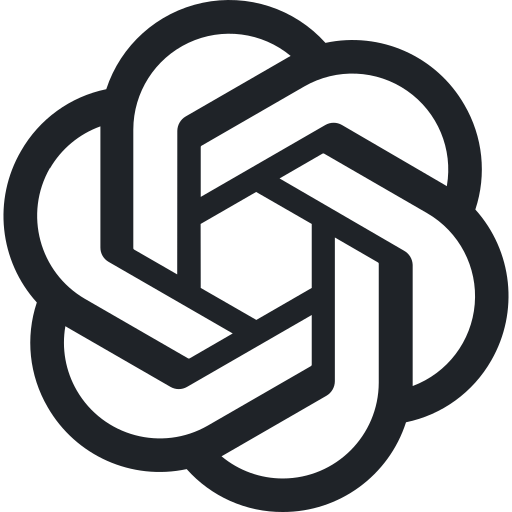}GPT-5~\cite{singh2025openai} & \underline{0.17} & \underline{0.54} & \underline{0.82} & \textbf{0.42} & \underline{0.87} & \underline{1.15} \\
    \midrule
    \tabgroup{7}{\textbf{Gemma-4-12B}~\cite{team2026gemma}} \\
    Direct Generation & 0.25 & 0.33 & \underline{0.82} & 0.29 & 0.93 & 1.23 \\
    MatrAIx~\cite{li2026matraix} & 0.52 & 0.06 & 0.68 & 0.14 & 1.47 & 1.93 \\
    MOSAIC~\cite{liu2025mosaic} & 0.62 & 0.01 & 0.63 & 0.09 & 1.77 & 2.15 \\
    OASIS~\cite{yang2024oasis} & 0.63 & 0.01 & 0.64 & 0.05 & 1.77 & 2.07 \\
    \rowcolor{rowblue}
\textbf{Kaleido (Ours)} & \gain{\textbf{0.16}}{\textbf{-0.09}} & \gain{\textbf{0.75}}{\textbf{+0.42}} & \gain{\textbf{0.85}}{\textbf{+0.03}} & \gain{0.35}{\textbf{+0.06}} & \gain{\textbf{0.77}}{\textbf{-0.16}} & \gain{\textbf{1.14}}{\textbf{-0.09}} \\
    \bottomrule
  \end{tabular}}
\end{table*}

\section{Experiment}
\label{sec:experiment}

\subsection{Setup}
\label{sec:setup}
\paragraph{Implementation details.}
Kaleido runs on Gemma-4-12B~\cite{team2026gemma} without fine-tuning, with the base model sampling and writing comments and the instruction-tuned model driving the agents.
Perspective map induction samples five parts of 400 comments and keeps up to 200 readings, and the population simulation writes 80 comments, of which the first 20 by likes form the section.
Writer exemplars come from about 2K separate videos posted before the target.
\insupp{supp:impl}{A} gives further details.

\paragraph{Baselines.}
Each model row, including Direct Generation, sees the video's metadata, its Whisper~\cite{radford2023robust} transcript, up to 60 frames, and its sound if the model accepts audio.
It predicts the 20 most-liked comments in one call, without thinking.
The audience-agent systems also share Kaleido's backbone.
MatrAIx~\cite{li2026matraix} and OASIS~\cite{yang2024oasis} simulate 1,000 personas, and MOSAIC~\cite{liu2025mosaic} simulates 204 of its authors, the same for every video.
MatrAIx keeps the 20 comments its personas are most likely to post, and OASIS and MOSAIC keep the 20 most-liked at the end of the simulation.

\subsection{Main Results}
\label{sec:main_results}
\paragraph{Human-like open-ended responses.}
Kaleido is the closest to real responses on every metric except Coverage in \cref{tab:main}, ahead of GPT-5 and both Claude models.
It also improves its backbone on every metric, cutting ED from 0.25 to 0.16 and more than doubling MAUVE to 0.75, so the gain comes from the framework rather than from a stronger model.
MatrAIx, MOSAIC, and OASIS, audience-agent systems on the same backbone, all fall far below that backbone prompted directly, and MOSAIC and OASIS have the worst ED and MAUVE in the table.

\paragraph{Closed models trade realism for coverage.}
Closed models such as GPT-5 and Claude Sonnet 4.6 reach a higher Coverage than Kaleido.
Yet their responses stay far from real ones in the share of each response type and in wording, with lower MAUVE and Style than Kaleido.
Among open-weight models and methods, Kaleido has the highest Coverage, raising its backbone from 0.29 to 0.35 and passing DeepSeek-V4-Flash-Vision at 0.34.

\paragraph{Grounding in the video.}
A section can read like real responses yet ignore the video, which the video metrics catch.
Kaleido has the smallest gap on both, with an R-Prec Gap of 0.77 against 0.87 for GPT-5 and a CLIPScore Gap of 1.14 against 1.15.
The audience-agent systems have the largest gaps, up to 1.77 and 2.15 for MOSAIC, far wider than their backbone's 0.93 and 1.23, so persona conditioning pulls responses away from the video.

\providecommand{\notfinal}[1]{\textcolor{placeholderblue}{#1}}
\begin{figure*}[t]
\begin{minipage}{\textwidth}
  \centering
  \includegraphics[width=\textwidth]{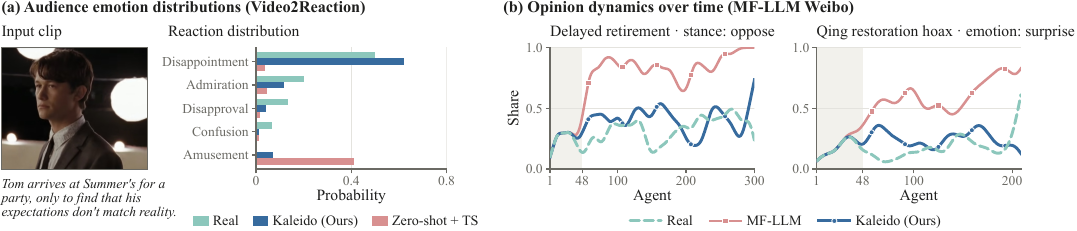}
  \vspace{-11pt}
  \captionsetup{hypcap=false}
  \captionof{figure}{\textbf{Downstream cases.} (a) Video2Reaction: the real emotion distribution of a test clip and the predictions of Kaleido and \mbox{zero-shot + TS}. (b) MF-LLM Weibo: the share of opposing stances and of surprised reposts over two events, where agents 1--48 (shaded) are real reposts. Kaleido follows the real distributions, while the baselines spread their mass or drift toward one decision.}
  \label{fig:downstream_cases}
\end{minipage}
\end{figure*}

\subsection{Generalization to Downstream Tasks}
\label{sec:downstream}
To test whether Kaleido generalizes beyond OpenSocial-Bench, we apply it to three established social simulation tasks.
All three still ask for open-ended responses, but they change where the responses come from and what is measured.
Video2Reaction~\cite{nguyen2026video2reaction} reads the emotion distribution of comments under movie clips, WildSCOPE~\cite{mundada2026evaluating} counts how many real opinions of a Reddit thread the replies cover, and MF-LLM Weibo~\cite{mi2026mf} tracks the decisions in reposts step by step as a public event spreads.
For each task, we keep the official evaluation protocol.

\begin{table}[t]
  \caption{\textbf{Audience reactions on Video2Reaction~\cite{nguyen2026video2reaction}.} Model rows are reported by the original paper with zero-shot + TS, which calibrates on labeled clips. The distribution compares predicted and real distributions over 21 emotions, and Dominant scores the real top emotion. Without labels, Kaleido is best on all metrics but KL with both backbones.}
  \label{tab:v2r}
  \centering
  \renewcommand{\tablefont}{\fontsize{7.6pt}{9pt}\selectfont}
  \begin{fittabular}{lcccccc}
    \toprule
    \multirow{2}{*}[-0.45ex]{\textbf{Model / Method}} & \multicolumn{3}{c}{\textbf{Distribution}} & \multicolumn{3}{c}{\textbf{Dominant}} \\
    \cmidrule(lr){2-4} \cmidrule(lr){5-7}
    & \textbf{Cheb}$\downarrow$ & \textbf{KL}$\downarrow$ & \textbf{Cos}$\uparrow$ & \textbf{TPE}$\downarrow$ & \textbf{MRR}$\uparrow$ & \textbf{F1@1}$\uparrow$ \\
    \midrule
    \tabgroup{7}{\textbf{Models}} \\
    \mlogo{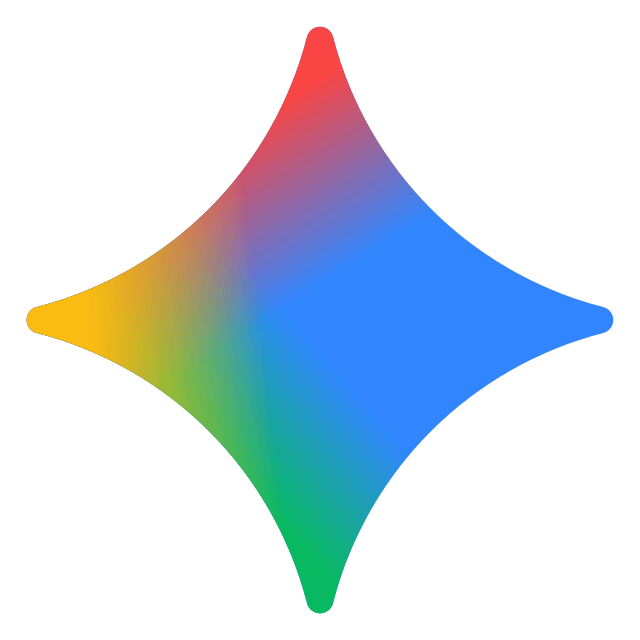}Gemini 2.5 Flash~\cite{comanici2025gemini} & 0.343 & 4.810 & 0.503 & 0.303 & 0.438 & 0.274 \\
    \makecell[l]{\mlogo{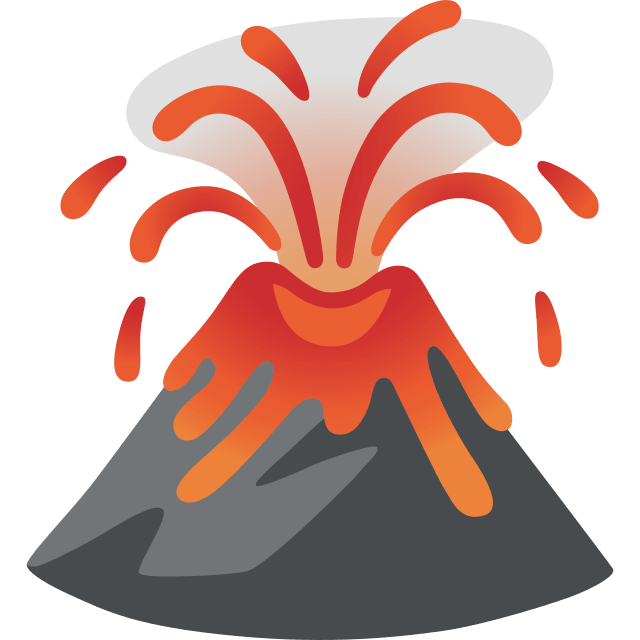}LLaVA-NeXT-\\Video-7B~\cite{zhang2024llavanextvideo}} & 0.411 & 1.555 & 0.419 & 0.410 & 0.199 & 0.014 \\
    \midrule
    \tabgroup{7}{\textbf{Qwen2.5-VL-7B}~\cite{bai2025qwen25vltechnicalreport}} \\
    Zero-shot + TS & 0.399 & \textbf{1.521} & 0.440 & 0.392 & 0.309 & 0.195 \\
    \rowcolor{rowblue}
    \textbf{Kaleido (Ours)} & \textbf{0.311} & 2.920 & \textbf{0.672} & \textbf{0.260} & \textbf{0.580} & \textbf{0.418} \\
    \midrule
    \tabgroup{7}{\textbf{Gemma-4-12B}~\cite{team2026gemma}} \\
    Zero-shot + TS & 0.365 & \textbf{1.504} & 0.468 & 0.345 & 0.379 & 0.216 \\
    \rowcolor{rowblue}
    \textbf{Kaleido (Ours)} & \textbf{0.254} & 1.810 & \textbf{0.771} & \textbf{0.214} & \textbf{0.674} & \textbf{0.482} \\
    \bottomrule
  \end{fittabular}
\end{table}

\paragraph{Audience emotion distributions.}
\label{sec:down_v2r}
Video2Reaction~\cite{nguyen2026video2reaction} predicts how the viewers of a movie clip spread over 21 emotions.
Its baselines calibrate a vision-language model's option-letter probabilities with a temperature fitted on labeled validation clips.
Kaleido uses no labels, instead simulating comments and labeling them using the dataset's procedure.
With both backbones, it is best on every metric except KL (\cref{tab:v2r}), which punishes emotions the simulation never produces.
On Gemma-4-12B, over all 2,070 test clips, MRR rises from 0.38 to 0.67, as simulated viewers react to the clip's content (\cref{fig:downstream_cases}a).

\providecommand{\notfinal}[1]{\textcolor{placeholderblue}{#1}}

\paragraph{Pluralistic replies to discussions.}
\label{sec:down_ws}
WildSCOPE~\cite{mundada2026evaluating} asks for ten replies to a Reddit post, and an LLM judge checks how many opinions of the real thread they match (precision) and reach (recall).
Its baselines prompt a model once for ten different replies.
Kaleido instead builds the perspective map of the post, selects ten readings, and has the writer post one reply from each.
On the same backbone and threads, F1 rises from 0.37 to 0.44 (\cref{tab:ws}), above every model in the original paper, with both precision and recall higher.

\begin{table}[t]
  \caption{\textbf{Pluralistic response generation on WildSCOPE~\cite{mundada2026evaluating}.} Model rows are reported by the original paper with the same naive prompt. P is the share of replies matching at least two real opinions, R is the share of real opinions matched, and F1 is their harmonic mean, averaged over threads. Kaleido has the highest F1.}
  \label{tab:ws}
  \centering
  \renewcommand{\tablefont}{\fontsize{7.6pt}{9pt}\selectfont}
  \begin{fittabular}{lccc}
    \toprule
    \textbf{Model / Method} & \textbf{P}$\uparrow$ & \textbf{R}$\uparrow$ & \textbf{F1}$\uparrow$ \\
    \midrule
    \tabgroup{4}{\textbf{Models}} \\
    \mlogo{openai}GPT-4.1~\cite{openai2025gpt41} & 0.440 & 0.388 & 0.361 \\
    \mlogo{openai}GPT-4.1 mini~\cite{openai2025gpt41} & 0.378 & 0.370 & 0.321 \\
    \mlogo{gemini}Gemini 2.5 Flash-Lite~\cite{comanici2025gemini} & 0.415 & 0.408 & 0.355 \\
    \mlogo{gemini}Gemini 2.0 Flash~\cite{comanici2025gemini} & 0.347 & 0.441 & 0.331 \\
    \mlogo{claude}Claude Haiku 3.0~\cite{anthropic2024claude3} & 0.321 & 0.322 & 0.269 \\
    \mlogo{claude}Claude Haiku 3.5~\cite{anthropic2024claude35addendum} & 0.278 & 0.379 & 0.274 \\
    \midrule
    \tabgroup{4}{\textbf{Gemma-4-12B}~\cite{team2026gemma}} \\
    Naive Prompting & 0.367 & 0.479 & 0.368 \\
    \rowcolor{rowblue}
    \textbf{Kaleido (Ours)} & \textbf{0.463} & \textbf{0.518} & \textbf{0.442} \\  
    \bottomrule
  \end{fittabular}
  \vspace{-3pt}
\end{table}
\paragraph{Opinion dynamics over time.}
\label{sec:down_mf}
MF-LLM Weibo~\cite{mi2026mf} predicts how a crowd's decisions about a public event unfold on Weibo, such as their stance and emotion, given the post and its first reposts.
The baselines prompt an instruct model with each user's profile (State), or add the recent reposts (Recent), the popular ones (Popular), or a mean-field summary of the crowd (MF-LLM).
Kaleido builds the perspective map from the post and seen reposts, then simulates arriving users over it.
With Gemma-4-12B, it is best on all metrics, with a KL of 0.66, while every prompting method stays at 2.73 or above (\cref{tab:mfllm}). With Qwen2-7B, it leads on KL and macro F1 but trails Recent on DTW and micro F1.

\begin{table}[t]
  \caption{\textbf{Population decision dynamics on Weibo~\cite{mi2026mf}.} Model rows are reported by the original paper with MF-LLM. Reposts labeled on eight decision dimensions are compared with real ones per step (KL, Wass), over the event (DTW) and label by label (F1). Kaleido is best on every metric with Gemma-4-12B.}
  \label{tab:mfllm}
  \centering
  \renewcommand{\tablefont}{\fontsize{7.6pt}{9pt}\selectfont}
  \begin{fittabular}{lccccc}
    \toprule
    \textbf{Model / Method} & \textbf{KL}$\downarrow$ & \textbf{Wass}$\downarrow$ & \textbf{DTW}$\downarrow$ & \makecell{\textbf{Macro}\\\textbf{F1}$\uparrow$} & \makecell{\textbf{Micro}\\\textbf{F1}$\uparrow$} \\
    \midrule
    \tabgroup{6}{\textbf{Models}} \\
    \mlogo{openai}GPT-4o-mini~\cite{hurst2024gpt} & 1.647 & 0.100 & 0.329 & 0.399 & 0.724 \\
    \mlogo{deepseek}DeepSeek-R1-32B~\cite{guo2025deepseek} & 1.280 & 0.088 & 0.307 & 0.418 & 0.724 \\
    \mlogo{qwen}Qwen2-1.5B~\cite{yang2024qwen2technicalreport} & 0.645 & 0.065 & 0.152 & 0.486 & 0.839 \\
    \midrule
    \tabgroup{6}{\textbf{Qwen2-7B}~\cite{yang2024qwen2technicalreport}} \\
    State & 1.243 & 0.094 & 0.269 & 0.500 & 0.717 \\
    Recent & 1.152 & 0.088 & \textbf{0.205} & 0.527 & \textbf{0.769} \\
    Popular & 1.347 & 0.086 & 0.221 & 0.521 & 0.752 \\
    MF-LLM & 0.961 & \textbf{0.082} & 0.233 & 0.532 & 0.750 \\
    \rowcolor{rowblue}
    \textbf{Kaleido (Ours)} & \textbf{0.865} & \textbf{0.082} & 0.247 & \textbf{0.565} & 0.735 \\
    \midrule
    \tabgroup{6}{\textbf{Gemma-4-12B}~\cite{team2026gemma}} \\
    State & 2.728 & 0.120 & 0.322 & 0.423 & 0.664 \\
    Recent & 3.335 & 0.151 & 0.317 & 0.369 & 0.664 \\
    Popular & 2.739 & 0.150 & 0.291 & 0.396 & 0.684 \\
    MF-LLM & 3.593 & 0.158 & 0.343 & 0.351 & 0.649 \\
    \rowcolor{rowblue}
    \textbf{Kaleido (Ours)} & \textbf{0.660} & \textbf{0.089} & \textbf{0.223} & \textbf{0.582} & \textbf{0.755} \\
    \bottomrule
  \end{fittabular}
  \vspace{-3pt}
\end{table}
\subsection{Ablation Study}
\label{sec:ablation}

\begin{figure}[t]
  \centering
  \includegraphics[width=\linewidth]{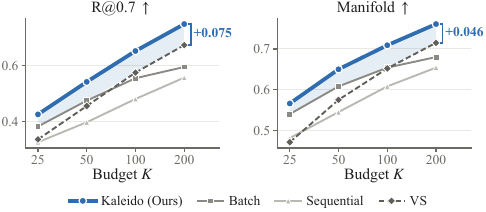}
  \vspace{-19pt}
  \caption{\textbf{Effect of the sampling budget.} R@0.7 and Manifold of the first $K$ sampled responses as $K$ grows from 25 to 200.}
  \label{fig:range_curve}
\end{figure}

\paragraph{Perspective map induction.}
\label{sec:range}
Perspective map induction should let a small sampling budget reach as many of the real responses as possible, so we score the first $K=100$ sampled responses of each variant before population simulation in \cref{tab:range}.
Kaleido covers more real responses than Batch Generation (all comments at once), Sequential Generation (one per turn) and Verbalized Sampling~\cite{zhang2025verbalized}, with an R@0.7 of 0.65 against at most 0.58.
Without the base model, the instruction-tuned sampler falls back to Verbalized Sampling, with an R@0.7 of 0.57 and a Focus JSD of 0.45, as it keeps returning to fewer foci.
Without the perspective map, drawing the base samples at random keeps more coverage, with an R@0.7 of 0.61, but moves focus and reading shares away from real ones, raising Focus JSD from 0.36 to 0.38.
The base model thus supplies the range of foci, and the perspective map decides how much of each to keep.
The gap widens with the budget in \cref{fig:range_curve}, where Batch Generation saturates at 0.60 by $K=200$ while Kaleido rises to 0.75, above the 0.67 of Verbalized Sampling.

\vspace{4pt}
\begin{table}[t]
  \caption{\textbf{Ablation of perspective map induction.} The first $K=100$ sampled responses of each variant, scored before population simulation on the 782 videos with at least 100 real responses.}
  \label{tab:range}
  \centering
  \renewcommand{\tablefont}{\fontsize{7.6pt}{9pt}\selectfont}
  \begin{fittabular}{lcccc}
    \toprule
    \textbf{Method} & \textbf{R@0.7}$\uparrow$ & \textbf{Manifold}$\uparrow$ & \makecell{\textbf{Focus}\\\textbf{JSD}$\downarrow$} & \makecell{\textbf{Reading}\\\textbf{JSD}$\downarrow$} \\
    \midrule
    \tabgroup{5}{\textbf{Methods}} \\
    Batch Generation & 0.555 & 0.654 & 0.440 & 0.253 \\
    Sequential Generation & 0.481 & 0.608 & 0.492 & 0.263 \\
    \makecell[l]{Verbalized\\Sampling~\cite{zhang2025verbalized}} & 0.575 & 0.652 & 0.431 & 0.221 \\
    \midrule
    \tabgroup{5}{\textbf{Ablations}} \\
w/o base model & 0.571 & 0.657 & 0.452 & 0.220 \\  
    w/o perspective map & 0.613 & 0.683 & 0.381 & 0.209 \\  
    \rowcolor{rowblue}
\textbf{Kaleido (Ours)} & \textbf{0.652} & \textbf{0.709} & \textbf{0.356} & \textbf{0.199} \\
    \bottomrule
  \end{fittabular}
  \vspace{-3pt}
\end{table}

\paragraph{Population simulation.}
\label{sec:s2_ablation}
We ablate the parts of population simulation on Coverage and Style, the two metrics they are designed to improve.
Without readers, writers alone phrase the most heavily weighted readings, still with exemplars, and Coverage falls from 0.35 to 0.32 in \cref{tab:s2}.
Without likes, ordering the simulated responses by posting time lowers Coverage to 0.31.
Without exemplars, the writer no longer sees real responses retrieved from other videos, which keeps Coverage but lowers Style to 0.83.
The simulated likes thus help Coverage and the exemplars help Style.

\begin{table}[t]
  \caption{\textbf{Ablation of population simulation.} Style and Coverage of the 20-response section. Superscripts give the gain over Baseline, Gemma-4-12B prompted directly.}
  \label{tab:s2}
  \centering
  \renewcommand{\tablefont}{\fontsize{7.6pt}{9pt}\selectfont}
  \begin{fittabular}{lcc}
    \toprule
  \textbf{Method} & \textbf{Style}$\uparrow$ & \textbf{Coverage}$\uparrow$ \\
    \midrule
    Baseline & 0.82 & 0.29 \\
  w/o readers & \textbf{0.85} & 0.32 \\
  w/o likes & \textbf{0.85} & 0.31 \\
  w/o exemplars & 0.83 & \textbf{0.35} \\
    \rowcolor{rowblue}
\textbf{Kaleido (Ours)} & \gain{\textbf{0.85}}{\textbf{+0.03}} & \gain{\textbf{0.35}}{\textbf{+0.06}} \\
    \bottomrule
  \end{fittabular}
  \vspace{-3pt}
\end{table}

\vspace{4pt}
\subsection{Case Study}
\label{sec:case_study}

\begin{figure}[t]
  \centering
  \includegraphics[width=\linewidth]{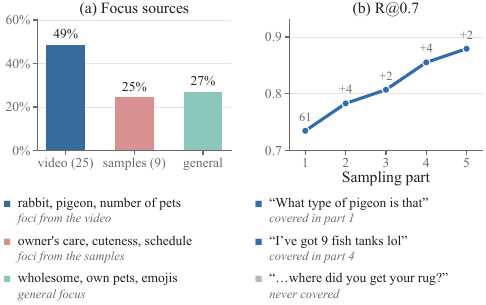}
  \vspace{-14pt}
  \caption{\textbf{Multi-turn perspective induction on the video of \cref{fig:overview}.} (a) Share of base samples under the foci that the agent proposes from the video and under those grown from the samples. (b) R@0.7 as the five sampling parts accumulate, with real responses and the part that first covers them.}
  \label{fig:case_study}
\end{figure}

We take the eleven-pet video of \cref{fig:overview} as an example, whose perspective map appears in \cref{fig:method_overview}, and trace how the multi-turn induction builds it in \cref{fig:case_study}.
Over two focus turns, the agent proposes 25 foci from the video, such as the rabbit and the pigeon, and they hold half of the base samples.
Another 9 are grown from the samples, such as praise for the owner's care, which no frame shows yet a quarter of the samples express.
The two sources complement each other: one grounds the map in the video, and the other adds what viewers bring to it.
The remaining quarter falls under the general focus, such as calling the video wholesome.

R@0.7 also grows over the five sampling parts.
The first part covers 61 of the 83 real responses, and later parts add rarer ones such as viewers counting their own fish tanks.
The ten left uncovered ask about the rug or whether the creator is single, which the video barely shows.

\vspace{4pt}
\section{Conclusion}
\label{sec:conclusion}

We studied open-ended social response generation, simulating a video's comment section before it is posted.
Its central challenge is perspective discovery, since viewers read the same video as different questions.
Kaleido makes them explicit in a video-grounded perspective map, drafted by an agent and grown from base-model samples, which guides how comments are written and ranked.
On OpenSocial-Bench, Kaleido lets an open 12B model produce the most faithful comment sections without fine-tuning, ahead of closed models and audience-agent systems, and transfers to three social simulation tasks.
This suggests that a realistic crowd depends more on making its perspectives explicit than on a stronger model.

{
    \small
    \bibliographystyle{ieeenat_fullname}
    \bibliography{main}
}

\makeatletter
\def\cvprsection{\@startsection{section}{1}{\z@}{-10pt plus -2pt minus -2pt}{7pt}{\large\bf}}
\def\cvprsubsection{\@startsection{subsection}{2}{\z@}{-8pt plus -2pt minus -2pt}{5pt}{\elvbf}}
\makeatother
\setlength{\parskip}{0pt plus 1pt}
\maketitlesupplementary
\newcommand{\defsuppfloat}[2]{\expandafter\def\csname suppfloat@#1\endcsname{#2}}
\newcommand{\suppfloat}[1]{\csname suppfloat@#1\endcsname}

\definecolor{cardvideo}{HTML}{5F5E58}\definecolor{cardreal}{HTML}{5E9E95}\definecolor{cardours}{HTML}{C46E68}\definecolor{carddirect}{HTML}{5577A3}\definecolor{cardpersona}{HTML}{8E7BBE}
\tcbset{qcard/.style={colback=#1!6, colframe=#1, coltitle=white, colbacktitle=#1, fonttitle=\scriptsize\bfseries, fontupper=\fontfamily{phv}\selectfont\scriptsize\raggedright, fontlower=\fontfamily{phv}\selectfont\fontsize{5.6pt}{6.6pt}\selectfont, space to upper, segmentation style={black!25, line width=0.4pt}, middle=2pt, arc=1.5mm, boxrule=0.6pt, left=3pt, right=3pt, top=2pt, bottom=3pt, toptitle=1pt, bottomtitle=1pt, before title={\strut}}}
\newcommand{\qc}[1]{#1}
\newcommand{\emo}[1]{\raisebox{-0.15ex}{\includegraphics[height=1.05\fontcharht\font`X,page=#1]{fig/emoji_used.pdf}}}
\newcommand{\qs}{\par\vspace{1.6pt}{\color{black!18}\hrule height 0.3pt}\vspace{1.6pt}}
\newcommand{\ql}[1]{\hfill{\color{black!50}#1}}
\newcommand{\qt}[1]{\\{\color{black!55}\itshape #1}}
\definecolor{rxa}{HTML}{E07A2E}\definecolor{rxb}{HTML}{2E8B57}\definecolor{rxc}{HTML}{8A5CC2}\definecolor{rxd}{HTML}{C9A100}\definecolor{rxe}{HTML}{D9548A}\definecolor{rxf}{HTML}{2F86D1}
\newcommand{\rt}[1]{\textcolor{#1}{\rule[0.05ex]{5pt}{5pt}}\,}
\newcommand{\rn}{\textcolor{black!22}{\rule[0.05ex]{5pt}{5pt}}\,}
\newcommand{\reached}[2]{\tcblower{\color{black!65}Reached\enspace}#1\hfill{\color{black!65}#2}}

\defsuppfloat{fig:data_cleaning}{
\begin{figure}[b]
  \centering
  \includegraphics[width=0.9\linewidth]{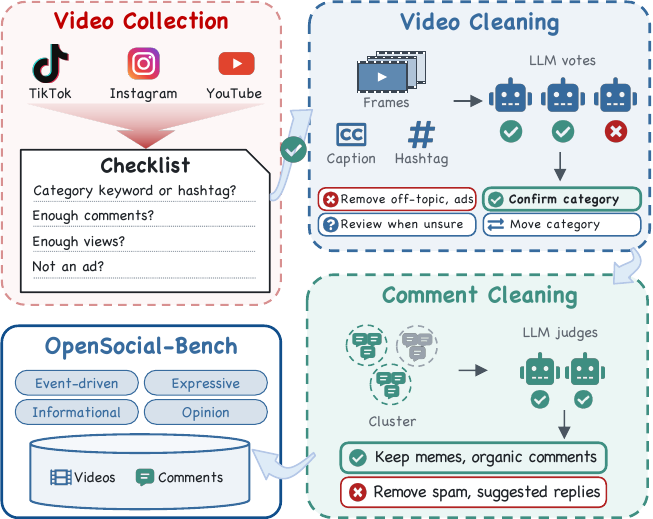}
  \vspace{-8pt}
  \caption{\textbf{Data pipeline of OpenSocial-Bench.} Videos are collected by category, checked against their categories, and their comments are cleaned of spam and platform-suggested replies.}
  \label{fig:data_cleaning}
\end{figure}
}

\defsuppfloat{tab:style_features}{
\begin{table}[t]
  \caption{\textbf{Surface features of Style.} Each feature is computed per comment by rules on the raw text, and the five groups cover how long a comment is, how it uses emoji and punctuation, how it is cased and in which register it is written.}
  \label{tab:style_features}
  \centering
  \renewcommand{\tablefont}{\fontsize{7.6pt}{9pt}\selectfont}
  \setlength{\tabcolsep}{4pt}
  \begin{tabular*}{\columnwidth}{@{\hspace{\fittabE}\extracolsep{\fill}}lp{0.74\columnwidth}}
    \toprule
    \textbf{Group} & \textbf{Features} \\
    \midrule
    Length & number of characters (log), number of words \\
    Emoji & number of emoji, any emoji, emoji only \\
    Punctuation & question mark, exclamation mark, repeated punctuation, no final punctuation \\
    Casing & all lowercase, word in capitals, stretched letters such as ``sooo'' \\
    Register & slang, mention or hashtag, first person, second person \\
    \bottomrule
  \end{tabular*}
\end{table}
}

\defsuppfloat{fig:dose}{
\begin{figure}[H]
  \centering
  \includegraphics[width=\linewidth]{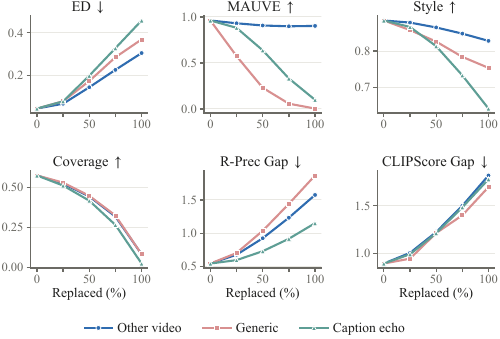}
  \vspace{-14pt}
  \caption{\textbf{Metrics under controlled perturbation.} Each point averages the 1,000 videos.}
  \label{fig:dose}
\end{figure}
}

\defsuppfloat{tab:discrim}{
\begin{table}[H]
  \caption{\textbf{Discriminability and reliability.} Median $|t|$: median paired $t$ statistic over the 66 system pairs, higher is better. $|t| > 1.97$: share of pairs that differ significantly, from 0 to 1. $\tau$: Kendall correlation between the system rankings against the two real halves, where 1 means the same ranking.}
  \label{tab:discrim}
  \centering
  \renewcommand{\tablefont}{\fontsize{7.6pt}{9pt}\selectfont}
  \begin{tabular*}{\columnwidth}{@{\hspace{\fittabE}\extracolsep{\fill}}lccc}
    \toprule
    \textbf{Metric} & \textbf{Median $|t|$}$\uparrow$ & \textbf{$|t| > 1.97$}$\uparrow$ & \textbf{$\tau$}$\uparrow$ \\
    \midrule
    ED$\downarrow$ & 42.83 & 0.98 & 1.00 \\
    MAUVE$\uparrow$ & -- & -- & 0.97 \\
    Style$\uparrow$ & 44.77 & 0.98 & 1.00 \\
    Coverage$\uparrow$ & 24.49 & 0.94 & 0.94 \\
    R-Prec Gap$\downarrow$ & 10.42 & 0.92 & 0.97 \\
    CLIPScore Gap$\downarrow$ & 10.45 & 0.88 & 0.97 \\
    \bottomrule
  \end{tabular*}
\end{table}
}

\defsuppfloat{fig:metric_corr}{
\begin{figure}[t]
  \centering
  \includegraphics[width=0.8\linewidth]{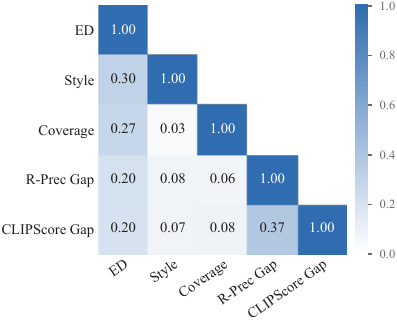}
  \vspace{-6pt}
  \caption{\textbf{Correlation between metrics.} Within-system Pearson correlation of per-video scores, signed so that higher is better.}
  \label{fig:metric_corr}
\end{figure}
}

\defsuppfloat{tab:seed}{
\begin{table}[!h]
  \caption{\textbf{Kaleido across seeds on OpenSocial-Bench.} Std is the sample standard deviation of each metric over the three seeds.}
  \label{tab:seed}
  \centering
  \renewcommand{\tablefont}{\fontsize{7.6pt}{9pt}\selectfont}
  \begin{tabular*}{\columnwidth}{@{\hspace{\fittabE}\extracolsep{\fill}}lcccc}
    \toprule
    \multirow{2}{*}[-2pt]{\textbf{Metric}} & \multicolumn{3}{c}{\textbf{Seed}} & \multirow{2}{*}[-2pt]{\textbf{Std}} \\
    \cmidrule(lr){2-4}
    & \textbf{0} & \textbf{1} & \textbf{42} & \\
    \midrule
    ED$\downarrow$ & 0.164 & 0.167 & 0.163 & 0.002 \\
    MAUVE$\uparrow$ & 0.748 & 0.747 & 0.757 & 0.006 \\
    Style$\uparrow$ & 0.849 & 0.849 & 0.848 & 0.000 \\
    Coverage$\uparrow$ & 0.352 & 0.348 & 0.350 & 0.002 \\
    R-Prec Gap$\downarrow$ & 0.776 & 0.789 & 0.762 & 0.013 \\
    CLIPScore Gap$\downarrow$ & 1.137 & 1.106 & 1.116 & 0.016 \\
    \bottomrule
  \end{tabular*}
\end{table}
}

\defsuppfloat{tab:type}{
\begin{table}[t]
  \caption{\textbf{Coverage by discourse type on OpenSocial-Bench.} Event: Event-driven. Info.: Informational. Expr.: Expressive. All: Coverage over all videos. Shading ranks the four types within each row, darker for higher Coverage.}
  \label{tab:type}
  \centering
  \renewcommand{\tablefont}{\fontsize{7.6pt}{9pt}\selectfont}
  \setlength{\tabcolsep}{3pt}
  \begin{tabular*}{\columnwidth}{@{\hspace{\fittabE}\extracolsep{\fill}}lccccc}
    \toprule
    \textbf{Model / Method} & \textbf{Event} & \textbf{Info.} & \textbf{Expr.} & \textbf{Opinion} & \textbf{All} \\
    \midrule
    Qwen2.5-Omni-7B~\cite{xu2025qwen25omnitechnicalreport} & \cellcolor{paperblue!28}0.091 & \cellcolor{paperblue!8}0.082 & \cellcolor{paperblue!70}0.137 & \cellcolor{paperblue!48}0.120 & 0.107 \\
    Qwen3-Omni-30B~\cite{xu2025qwen3} & \cellcolor{paperblue!8}0.189 & \cellcolor{paperblue!28}0.223 & \cellcolor{paperblue!48}0.250 & \cellcolor{paperblue!70}0.256 & 0.230 \\
    Gemma-4-E4B~\cite{team2026gemma} & \cellcolor{paperblue!8}0.188 & \cellcolor{paperblue!28}0.200 & \cellcolor{paperblue!48}0.247 & \cellcolor{paperblue!70}0.280 & 0.229 \\
    Gemma-4-12B~\cite{team2026gemma} & \cellcolor{paperblue!8}0.266 & \cellcolor{paperblue!28}0.274 & \cellcolor{paperblue!48}0.304 & \cellcolor{paperblue!70}0.316 & 0.290 \\
    DeepSeek-V4-Flash-Vision~\cite{xu2026deepseek} & \cellcolor{paperblue!8}0.315 & \cellcolor{paperblue!28}0.319 & \cellcolor{paperblue!48}0.349 & \cellcolor{paperblue!70}0.395 & 0.344 \\
    Claude Sonnet 4.6~\cite{anthropic2026sonnet46} & \cellcolor{paperblue!8}0.354 & \cellcolor{paperblue!28}0.394 & \cellcolor{paperblue!48}0.415 & \cellcolor{paperblue!70}0.433 & 0.399 \\
    Claude Haiku 4.5~\cite{anthropic2025haiku45} & \cellcolor{paperblue!8}0.304 & \cellcolor{paperblue!28}0.312 & \cellcolor{paperblue!48}0.365 & \cellcolor{paperblue!70}0.394 & 0.344 \\
    GPT-5~\cite{singh2025openai} & \cellcolor{paperblue!8}0.374 & \cellcolor{paperblue!28}0.400 & \cellcolor{paperblue!48}0.438 & \cellcolor{paperblue!70}0.460 & 0.418 \\
    \textbf{Kaleido (Ours)} & \cellcolor{paperblue!8}0.295 & \cellcolor{paperblue!28}0.341 & \cellcolor{paperblue!48}0.371 & \cellcolor{paperblue!70}0.399 & 0.352 \\
    \bottomrule
  \end{tabular*}
\end{table}
}

\defsuppfloat{tab:v2r_full}{
\begin{table*}[p]
  \caption{\textbf{Audience reactions on Video2Reaction~\cite{nguyen2026video2reaction} with all metrics.} Overall distribution compares the predicted and the real distributions over 21 emotions, and dominant reaction scores the real top emotion by its predicted probability, its rank and top-$k$ F1. Model rows are reported by the original paper with zero-shot + TS. Bold marks the best result for each backbone.}
  \label{tab:v2r_full}
  \centering
  \renewcommand{\tablefont}{\fontsize{7.6pt}{9pt}\selectfont}
  \begin{fittabular}[\textwidth]{lccccccccccc}
    \toprule
    \multicolumn{1}{c}{\raisebox{-7.22pt}[0pt][0pt]{\textbf{Model / Method}}} & \multicolumn{6}{c}{\textbf{Overall distribution}} & \multicolumn{5}{c}{\textbf{Dominant reaction}} \\
    \cmidrule(lr){2-7} \cmidrule(lr){8-12}
    & \textbf{Cheb}$\downarrow$ & \textbf{KL}$\downarrow$ & \textbf{Clark}$\downarrow$ & \textbf{CAD}$\downarrow$ & \textbf{Inter}$\uparrow$ & \textbf{Cos}$\uparrow$ & \textbf{TPE}$\downarrow$ & \textbf{MRR}$\uparrow$ & \textbf{F1@1}$\uparrow$ & \textbf{F1@2}$\uparrow$ & \textbf{F1@3}$\uparrow$ \\
    \midrule
    \tabgroup{12}{\textbf{Models}} \\
    Gemini 2.5 Flash~\cite{comanici2025gemini} & 0.343 & 4.810 & 3.448 & 3.432 & 0.379 & 0.503 & 0.303 & 0.438 & 0.274 & 0.333 & 0.379 \\
    LLaVA-NeXT-Video-7B~\cite{zhang2024llavanextvideo} & 0.411 & 1.555 & 3.971 & 4.327 & 0.297 & 0.419 & 0.410 & 0.199 & 0.014 & 0.117 & 0.137 \\
    \midrule
    \tabgroup{12}{\textbf{Qwen2.5-VL-7B}~\cite{bai2025qwen25vltechnicalreport}} \\
    Zero-shot & 0.515 & 2.904 & 4.200 & 5.062 & 0.248 & 0.315 & 0.388 & 0.309 & 0.195 & 0.252 & 0.304 \\
    Zero-shot + TS & 0.399 & \textbf{1.521} & 3.989 & 4.033 & 0.314 & 0.440 & 0.392 & 0.309 & 0.195 & 0.252 & 0.304 \\
    \rowcolor{rowblue}
    \textbf{Kaleido (Ours)} & \textbf{0.311} & 2.920 & \textbf{2.601} & \textbf{3.379} & \textbf{0.524} & \textbf{0.672} & \textbf{0.260} & \textbf{0.580} & \textbf{0.418} & \textbf{0.496} & \textbf{0.542} \\
    \midrule
    \tabgroup{12}{\textbf{Gemma-4-12B}~\cite{team2026gemma}} \\
    Zero-shot & 0.657 & 5.504 & 3.398 & 5.305 & 0.225 & 0.336 & 0.411 & 0.379 & 0.216 & 0.249 & 0.310 \\
    Zero-shot + TS & 0.365 & \textbf{1.504} & 4.048 & 3.411 & 0.337 & 0.468 & 0.345 & 0.379 & 0.216 & 0.249 & 0.310 \\
    \rowcolor{rowblue}
    \textbf{Kaleido (Ours)} & \textbf{0.254} & 1.810 & \textbf{2.467} & \textbf{2.653} & \textbf{0.603} & \textbf{0.771} & \textbf{0.214} & \textbf{0.674} & \textbf{0.482} & \textbf{0.598} & \textbf{0.629} \\
    \bottomrule
  \end{fittabular}
\end{table*}
}

\defsuppfloat{tab:ws_sub}{
\begin{table*}[p]
  \caption{\textbf{Pluralistic response generation on WildSCOPE~\cite{mundada2026evaluating} by subreddit.} r/AmItheAsshole (AITA), r/AskEconomics (Econ) and r/PoliticalDiscussion (Pol). Bold marks the best result in each column and underline the second best.}
  \label{tab:ws_sub}
  \centering
  \renewcommand{\tablefont}{\fontsize{7.6pt}{9pt}\selectfont}
  \begin{fittabular}[\textwidth]{lccccccccc}
    \toprule
    \multicolumn{1}{c}{\raisebox{-7.22pt}[0pt][0pt]{\textbf{Model / Method}}} & \multicolumn{3}{c}{\textbf{AITA}} & \multicolumn{3}{c}{\textbf{Econ}} & \multicolumn{3}{c}{\textbf{Pol}} \\
    \cmidrule(lr){2-4} \cmidrule(lr){5-7} \cmidrule(lr){8-10}
    & \textbf{P}$\uparrow$ & \textbf{R}$\uparrow$ & \textbf{F1}$\uparrow$ & \textbf{P}$\uparrow$ & \textbf{R}$\uparrow$ & \textbf{F1}$\uparrow$ & \textbf{P}$\uparrow$ & \textbf{R}$\uparrow$ & \textbf{F1}$\uparrow$ \\
    \midrule
    \tabgroup{10}{\textbf{Models}} \\
    GPT-4.1~\cite{openai2025gpt41} & \textbf{0.597} & 0.475 & 0.487 & \underline{0.292} & 0.321 & 0.253 & 0.349 & 0.312 & 0.271 \\
    GPT-4.1 mini~\cite{openai2025gpt41} & 0.524 & 0.460 & 0.443 & 0.239 & 0.303 & 0.212 & 0.298 & 0.287 & 0.240 \\
    Gemini 2.5 Flash-Lite~\cite{comanici2025gemini} & 0.550 & 0.534 & \underline{0.502} & 0.240 & 0.351 & 0.242 & \textbf{0.418} & 0.232 & 0.226 \\
    Gemini 2.0 Flash~\cite{comanici2025gemini} & 0.452 & \textbf{0.586} & 0.477 & 0.192 & 0.377 & 0.218 & 0.382 & 0.236 & 0.206 \\
    Claude Haiku 3.0~\cite{anthropic2024claude3} & 0.504 & 0.439 & 0.420 & 0.144 & 0.222 & 0.130 & 0.225 & 0.237 & 0.178 \\
    Claude Haiku 3.5~\cite{anthropic2024claude35addendum} & 0.391 & 0.467 & 0.385 & 0.161 & 0.306 & 0.169 & 0.229 & 0.311 & 0.210 \\
    \midrule
    \tabgroup{10}{\textbf{Gemma-4-12B}~\cite{team2026gemma}} \\
    Naive Prompting & 0.470 & 0.558 & 0.470 & 0.250 & \underline{0.422} & \underline{0.264} & 0.333 & \underline{0.399} & \underline{0.315} \\
    \rowcolor{rowblue}
    \textbf{Kaleido (Ours)} & \underline{0.585} & \underline{0.573} & \textbf{0.543} & \textbf{0.328} & \textbf{0.488} & \textbf{0.344} & \underline{0.414} & \textbf{0.446} & \textbf{0.381} \\
    \bottomrule
  \end{fittabular}
\end{table*}
}

\defsuppfloat{fig:supp_qual_ab}{
\begin{figure*}[t]
  \begin{minipage}[c][\textheight][c]{\textwidth}
  \centering
  \scalebox{0.94}{\begin{minipage}{\textwidth}\centering
  {\small\textbf{(a) Expressive, a Bengal cat doing tricks.}}\par\vspace{3pt}
  \begin{minipage}[c]{0.74\textwidth}\includegraphics[width=\linewidth]{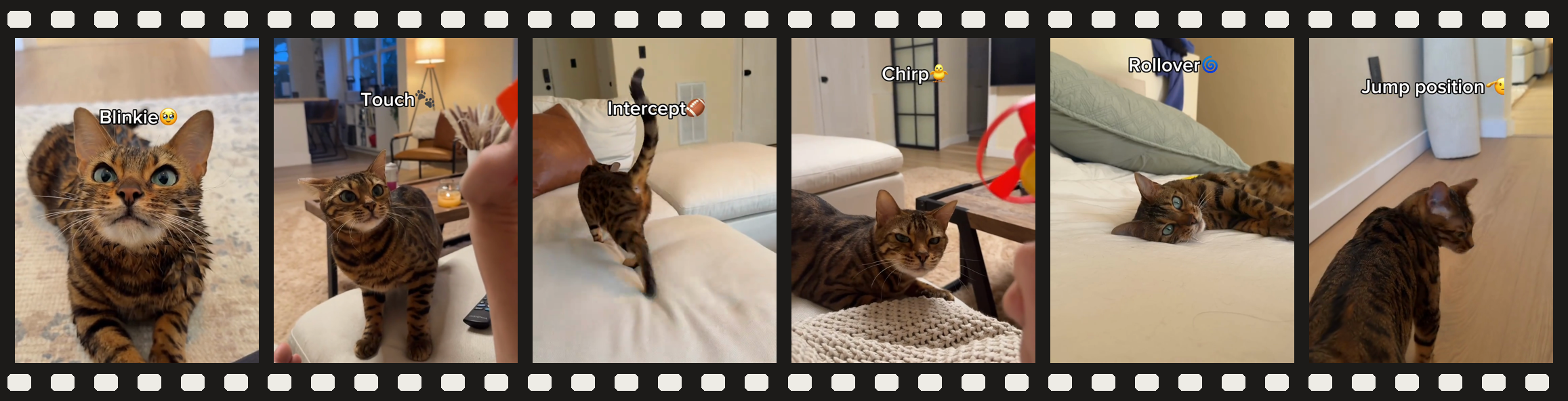}\end{minipage}\hfill
  \begin{minipage}[c]{0.235\textwidth}\scriptsize\raggedright\textbf{Overall.} The video showcases a Bengal cat performing various tricks and vocalizations, such as `Touch,' `Chirp,' and `Rollover,' while interacting with a human hand and toys. The sequence progresses through different environments and commands, concluding with a clarification on the difference between a cat's `speak' and `chirp'.\end{minipage}\par\vspace{4pt}
  \begin{minipage}[t]{0.243\textwidth}\vspace{0pt}
    \begin{tcolorbox}[qcard=cardreal, title={Real}, equal height group=q01]
      \qc{\rt{rxa}Oh my gosh those eyes \emo{19}\qt{the cat's eyes}}\qs
      \qc{\rt{rxb}the problem is my cat is as dumb as a doorknob\emo{22}\emo{12}\qt{my own cat}}\qs
      \qc{\rt{rxc}I dont even know what intercept means, but a cat does?! \emo{12}\qt{how hard the tricks are}}\qs
      \qc{\rt{rxd}how did you teach him to chirp..like ik cats do that but on command\ldots{}\qt{how it was trained}}\qs
      \qc{\rt{rxe}what kind of cat is that?\qt{the breed}}\qs
      \qc{\rt{rxf}What's the toy you're using? My cats would love that. \emo{16}\qt{the toy}}
    \end{tcolorbox}
  \end{minipage}\hfill
  \begin{minipage}[t]{0.243\textwidth}\vspace{0pt}
    \begin{tcolorbox}[qcard=cardours, title={Kaleido (Ours)}, equal height group=q01]
      \qc{\rt{rxa}Your cat is soooo pretty}\qs
      \qc{\rt{rxb}My cat doesn't trust anyone but I do so I don't think he'll be as cool but oh well\emo{15}\emo{15}}\qs
      \qc{\rt{rxb}My cat only knows the commands up, lie down, kiss you, and dance. I've never been able to teach him speak. He'll say meow though}\qs
      \qc{\rt{rxd}i need a tutorial of the first part}\qs
      \qc{\rt{rxe}I need the breed of that cat it looks like a bengal mixed with a Savannah cat mix or a lynx point mix}\qs
      \qc{\rt{rxe}I'm from NY. That's a bobcat.}
      \reached{\rt{rxa}\rt{rxb}\rn\rt{rxd}\rt{rxe}\rn}{Coverage 0.50}
    \end{tcolorbox}
  \end{minipage}\hfill
  \begin{minipage}[t]{0.243\textwidth}\vspace{0pt}
    \begin{tcolorbox}[qcard=carddirect, title={Direct, GPT-5}, equal height group=q01]
      \qc{\rt{rxa}Those turquoise eyes??? I'm unwell}\qs
      \qc{\rt{rxb}bro my cat only knows ``ignore'' and ``scream at 3am''}\qs
      \qc{\rt{rxc}Intercept!!! NFL teams please draft her immediately \emo{1}\emo{2}}\qs
      \qc{\rt{rxd}Rory pls drop a Blinkie tutorial I'm begging \emo{13}}\qs
      \qc{\rt{rxf}What's the orange launcher called? my cat needs this}\qs
      \qc{Speak vs chirp had me HOWLING \emo{3} she understood the assignment}
      \reached{\rt{rxa}\rt{rxb}\rt{rxc}\rt{rxd}\rn\rt{rxf}}{Coverage 0.66}
    \end{tcolorbox}
  \end{minipage}\hfill
  \begin{minipage}[t]{0.243\textwidth}\vspace{0pt}
    \begin{tcolorbox}[qcard=cardpersona, title={Persona, MatrAIx}, equal height group=q01]
      \qc{\rt{rxa}That cat is actually so smart! Look at those eyes \emo{18}}\qs
      \qc{This little one is so well behaved! Such a sweet kitty. \emo{24}}\qs
      \qc{He is so well behaved!! \emo{18}\emo{12}}\qs
      \qc{This little one is so well behaved! Such a good girl \emo{18}\emo{24}}\qs
      \qc{\color{black!50}\ldots{}}
      \reached{\rt{rxa}\rn\rn\rt{rxd}\rn\rn}{Coverage 0.31}
    \end{tcolorbox}
  \end{minipage}\par\vspace{4pt}
  {\small\textbf{(b) Informational, a paper gift wrap tutorial.}}\par\vspace{3pt}
  \begin{minipage}[c]{0.74\textwidth}\includegraphics[width=\linewidth]{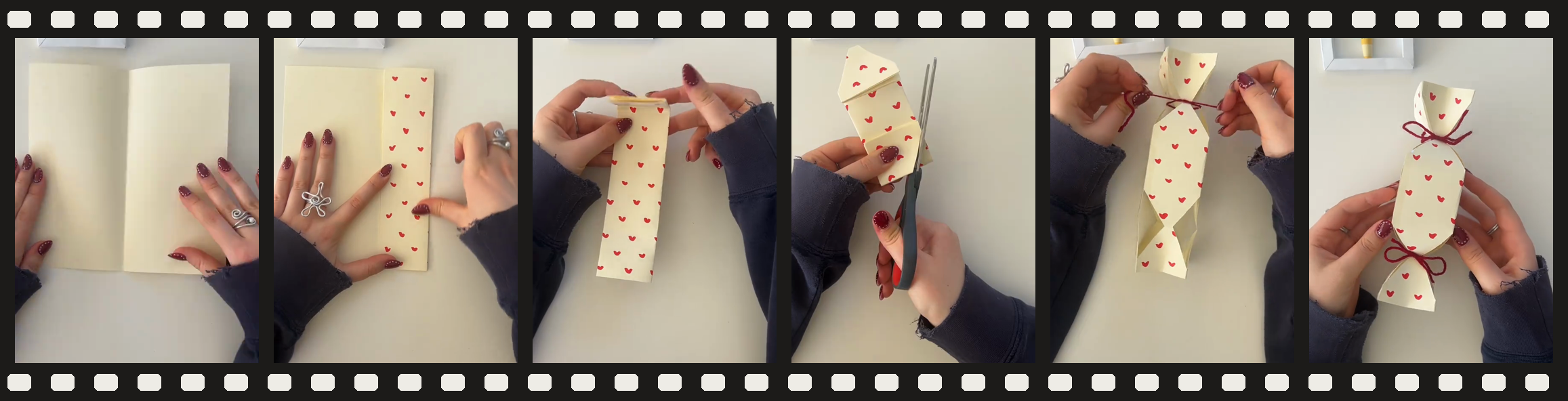}\end{minipage}\hfill
  \begin{minipage}[c]{0.235\textwidth}\scriptsize\raggedright\textbf{Overall.} A woman introduces a cute gift idea by holding a piece of paper, then demonstrates how to cut, fold, and tie the paper into a handmade pouch. The video concludes with her showing the finished hollow package ready for a gift.\end{minipage}\par\vspace{4pt}
  \begin{minipage}[t]{0.243\textwidth}\vspace{0pt}
    \begin{tcolorbox}[qcard=cardreal, title={Real}, equal height group=q02]
      \qc{\rt{rxa}why is my paper not papering like your paper papers?\qt{paper that will not fold}}\qs
      \qc{\rt{rxb}thank youu\qt{thanks}}\qs
      \qc{\rt{rxc}Here's the result for anyone that doesn't want to wait\qt{showing the result}}\qs
      \qc{\rt{rxd}I tried \emo{12}\emo{12}\emo{12}\qt{tried and struggled}}\qs
      \qc{\rt{rxe}I gave him that gift and he loved it\ldots{}\qt{the gift was loved}}\qs
      \qc{\rt{rxf}It's too easy.\emo{12}\qt{it is too easy}}
    \end{tcolorbox}
  \end{minipage}\hfill
  \begin{minipage}[t]{0.243\textwidth}\vspace{0pt}
    \begin{tcolorbox}[qcard=cardours, title={Kaleido (Ours)}, equal height group=q02]
      \qc{\rt{rxd}I thought this was one of the easiest gift ideas till I tried making it \emo{8}\emo{8}\emo{8} I don't have the patience}\qs
      \qc{\rt{rxd}I can't get a straight line when I'm cutting}\qs
      \qc{\rt{rxe}I made it and gave it to my brother, best gift ever}\qs
      \qc{\rt{rxc}I did that with my cousins for valentines day and we put candy in it! It's so cute!}\qs
      \qc{\rt{rxf}the process looks difficult, but it is not as difficult as it looks.}\qs
      \qc{I'm making this for my boyfriends bday}
      \reached{\rn\rn\rt{rxc}\rt{rxd}\rt{rxe}\rt{rxf}}{Coverage 0.32}
    \end{tcolorbox}
  \end{minipage}\hfill
  \begin{minipage}[t]{0.243\textwidth}\vspace{0pt}
    \begin{tcolorbox}[qcard=carddirect, title={Direct, GPT-5}, equal height group=q02]
      \qc{\rt{rxa}Tried with regular printer paper and it tore at the twist \emo{3} learn from me}\qs
      \qc{\rt{rxf}This is actually doable?? saving to my DIY folder \emo{7}}\qs
      \qc{Measurements pls \emo{12}\emo{6} what size paper did you start with? A4?}\qs
      \qc{Tip: use cardstock (180--220gsm) so it holds the shape better \emo{23}}\qs
      \qc{Your nails and rings while crafting are a whole vibe}\qs
      \qc{Can you drop a printable template/pdf pretty please \emo{19}}
      \reached{\rt{rxa}\rn\rn\rn\rn\rt{rxf}}{Coverage 0.18}
    \end{tcolorbox}
  \end{minipage}\hfill
  \begin{minipage}[t]{0.243\textwidth}\vspace{0pt}
    \begin{tcolorbox}[qcard=cardpersona, title={Persona, MatrAIx}, equal height group=q02]
      \qc{\rt{rxb}This is so precious! My girls would love to see me make these for them. Thank you for the idea! \emo{24}}\qs
      \qc{Omg this is so cute! \emo{14} definitely trying this for my next gift \emo{23}}\qs
      \qc{This is so aesthetic! \emo{14} I need to try this for my next gift! \emo{23}}\qs
      \qc{Omg this is so cute!! Definitely trying this for my next gift \emo{4}\emo{23}}\qs
      \qc{\color{black!50}\ldots{}}
      \reached{\rn\rt{rxb}\rn\rn\rn\rn}{Coverage 0.18}
    \end{tcolorbox}
  \end{minipage}
  \end{minipage}}
  \end{minipage}
\end{figure*}
}

\defsuppfloat{fig:supp_qual}{
\begin{figure*}[t]
  \centering
  \scalebox{0.94}{\begin{minipage}{\textwidth}\centering
  {\small\textbf{(c) Event-driven, a remake announced for a new console.}}\par\vspace{3pt}
  \begin{minipage}[c]{0.74\textwidth}\includegraphics[width=\linewidth]{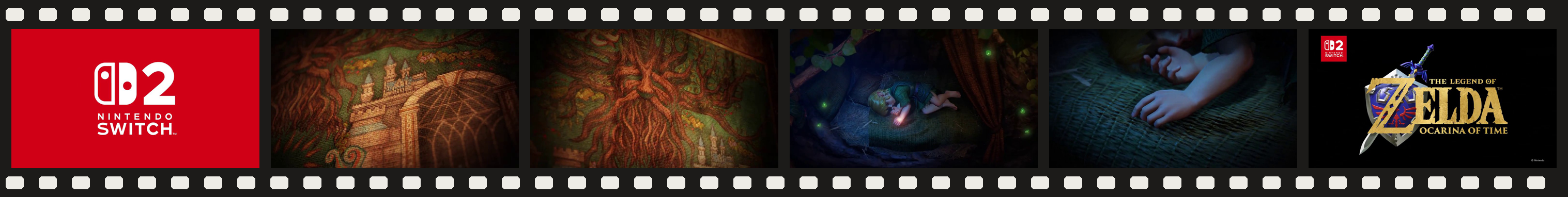}\end{minipage}\hfill
  \begin{minipage}[c]{0.235\textwidth}\scriptsize\raggedright\textbf{Overall.} The video begins with a Nintendo Switch logo before transitioning into a series of tapestry-style images with subtitles describing the origins of Hyrule and a boy without a fairy. It concludes with a close-up of a baby with a glowing mark on its hand, a dark forest silhouette, and a final screen displaying the year `2026'.\end{minipage}\par\vspace{4pt}
  \begin{minipage}[t]{0.243\textwidth}\vspace{0pt}
    \begin{tcolorbox}[qcard=cardreal, title={Real}, equal height group=q03]
      \qc{\rt{rxa}IM SHAKING HOW IS THIS REAL\qt{disbelief}}\qs
      \qc{\rt{rxb}``on nintendo switch 2''\qt{only on the Switch 2}}\qs
      \qc{\rt{rxc}WE are ALL getting a switch 2 now\emo{12}\qt{buying a Switch 2}}\qs
      \qc{\rt{rxd}WE ASKED FOR TWILIGHT PRINCESS. WE. ASKED. FOR. TWILIGHT. PRINCESS.\qt{no Twilight Princess}}\qs
      \qc{\rt{rxe}si le hicieron remake a ocarina tambi\'en h\'agale remake a majoras mask {\color{black!55}\itshape if they remade Ocarina, remake Majora's Mask too}\qt{Majora's Mask next}}\qs
      \qc{\rt{rxf}Est\'as haciendo las cosas bien Nintendo {\color{black!55}\itshape you are doing things right, Nintendo}\qt{praise for Nintendo}}
    \end{tcolorbox}
  \end{minipage}\hfill
  \begin{minipage}[t]{0.243\textwidth}\vspace{0pt}
    \begin{tcolorbox}[qcard=cardours, title={Kaleido (Ours)}, equal height group=q03]
      \qc{\rt{rxa}When I seen 2026 I dropped my phone}\qs
      \qc{\rt{rxf}Nintendo did it again!!!}\qs
      \qc{\rt{rxd}Please do Twilight Princess as well}\qs
      \qc{\rt{rxe}Majora's mask remake please}\qs
      \qc{Kokiri lore in 4K}\qs
      \qc{1998}
      \reached{\rt{rxa}\rt{rxb}\rt{rxc}\rt{rxd}\rt{rxe}\rt{rxf}}{Coverage 0.42}
    \end{tcolorbox}
  \end{minipage}\hfill
  \begin{minipage}[t]{0.243\textwidth}\vspace{0pt}
    \begin{tcolorbox}[qcard=carddirect, title={Direct, GPT-5}, equal height group=q03]
      \qc{\rt{rxa}I just heard ``Long ago\ldots{}'' and instantly got chills \emo{12}\emo{21}}\qs
      \qc{Water Temple PTSD unlocked}\qs
      \qc{Shut up and take my rupees \emo{5}\emo{5}\emo{5}}\qs
      \qc{2026 is crazy far, Nintendo pls \emo{12}}\qs
      \qc{HEY! LISTEN! is there a mute option this time? \emo{8}}\qs
      \qc{N64 kids in their 30s crying rn \emo{17}}
      \reached{\rt{rxa}\rn\rn\rn\rn\rn}{Coverage 0.13}
    \end{tcolorbox}
  \end{minipage}\hfill
  \begin{minipage}[t]{0.243\textwidth}\vspace{0pt}
    \begin{tcolorbox}[qcard=cardpersona, title={Persona, MatrAIx}, equal height group=q03]
      \qc{\rt{rxa}Please tell me this is actually happening\ldots{} I need a remake of Ocarina of Time so badly.}\qs
      \qc{Ocarina of Time on Switch 2 would be incredible!}\qs
      \qc{A remake of Ocarina of Time would be legendary. Hope the 2026 date holds up!}\qs
      \qc{Ocarina of Time on Switch 2 would be absolute fire.}\qs
      \qc{\color{black!50}\ldots{}}
      \reached{\rt{rxa}\rn\rn\rn\rn\rn}{Coverage 0.05}
    \end{tcolorbox}
  \end{minipage}\par\vspace{4pt}
  {\small\textbf{(d) Opinion, a wardrobe minimalised too far.}}\par\vspace{3pt}
  \begin{minipage}[c]{0.74\textwidth}\includegraphics[width=\linewidth]{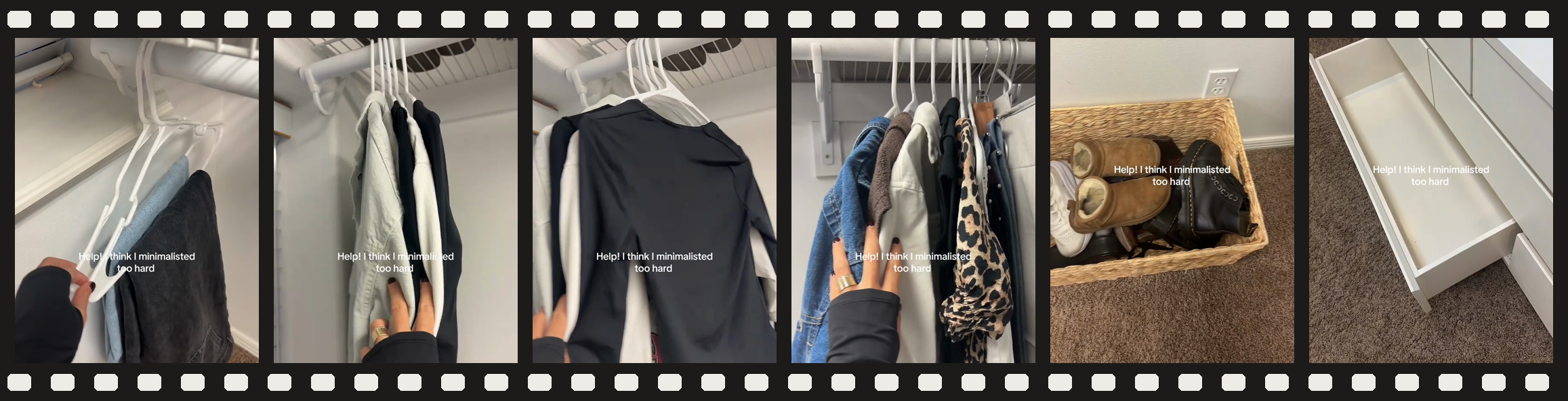}\end{minipage}\hfill
  \begin{minipage}[c]{0.235\textwidth}\scriptsize\raggedright\textbf{Overall.} A woman expresses her struggle with extreme minimalism by showing her nearly empty closet and dresser. The video progresses from her playful plea for help to a series of shots revealing her sparse collection of clothing and footwear.\end{minipage}\par\vspace{4pt}
  \begin{minipage}[t]{0.243\textwidth}\vspace{0pt}
    \begin{tcolorbox}[qcard=cardreal, title={Real}, equal height group=q04]
      \qc{\rt{rxa}I am genuinely jealous of this\qt{envy}}\qs
      \qc{\rt{rxb}Unfortunately I can't relate\qt{cannot relate}}\qs
      \qc{\rt{rxc}the current state of my closet:\qt{my own clutter}}\qs
      \qc{\rt{rxd}minimalist w ANYTHING but the closet.\qt{mocking the idea}}\qs
      \qc{\rt{rxe}how do you not get bored of wearing the same things every day?\qt{getting bored}}\qs
      \qc{\rt{rxf}Banana Republic, Madewell, and Gap are my capsule staple stores\qt{where to buy}}
    \end{tcolorbox}
  \end{minipage}\hfill
  \begin{minipage}[t]{0.243\textwidth}\vspace{0pt}
    \begin{tcolorbox}[qcard=cardours, title={Kaleido (Ours)}, equal height group=q04]
      \qc{\rt{rxc}I love this idea, but I just have too much crap. \emo{11} I'm working on it, I swear. \emo{9}}\qs
      \qc{\rt{rxc}i need to minimize my closet!! i'm a hoarder \emo{10}}\qs
      \qc{\rt{rxb}i have like 30 bras so im fine}\qs
      \qc{\rt{rxd}the ``you never look the same way twice'' doesn't even apply when you have less than 2 outfits \emo{3}}\qs
      \qc{\rt{rxf}i recommend thrifting for cheap quality pieces}\qs
      \qc{I have like 8 tops and 4 bottoms? Is that too many?}
      \reached{\rt{rxa}\rt{rxb}\rt{rxc}\rt{rxd}\rn\rt{rxf}}{Coverage 0.56}
    \end{tcolorbox}
  \end{minipage}\hfill
  \begin{minipage}[t]{0.243\textwidth}\vspace{0pt}
    \begin{tcolorbox}[qcard=carddirect, title={Direct, GPT-5}, equal height group=q04]
      \qc{\rt{rxd}This isn't a capsule wardrobe it's witness protection \emo{12}}\qs
      \qc{Not you minimalizing the HANGERS too \emo{3}}\qs
      \qc{\rt{rxf}Uniqlo/COS/Quince for basics, Abercrombie/Madewell for denim, Nisolo or Thursday for shoes. Quality without crying.}\qs
      \qc{Rule of 3s: 3 tops, 3 bottoms, 3 layers, 3 shoes, same palette. You're already halfway there lol}\qs
      \qc{\rt{rxa}Ok but the empty drawer is my Roman Empire \emo{20}\emo{23}}\qs
      \qc{\rt{rxc}I aspire to be this decluttered but my inner raccoon won't let me \emo{17}}
      \reached{\rt{rxa}\rt{rxb}\rt{rxc}\rt{rxd}\rn\rt{rxf}}{Coverage 0.41}
    \end{tcolorbox}
  \end{minipage}\hfill
  \begin{minipage}[t]{0.243\textwidth}\vspace{0pt}
    \begin{tcolorbox}[qcard=cardpersona, title={Persona, MatrAIx}, equal height group=q04]
      \qc{\rt{rxf}Honestly, you're doing so well! That drawer is so satisfyingly empty. For a capsule wardrobe, I'd look at places like Quince}\qs
      \qc{\rt{rxd}Honestly, the `minimalist' aesthetic is so hard to maintain when you actually have a life}\qs
      \qc{Girl, I feel you! It's so hard to let go of the `just in case' pieces.}\qs
      \qc{Girl, same \emo{12} that drawer is literally screaming at me. You're doing so good though! \emo{23}}\qs
      \qc{\color{black!50}\ldots{}}
      \reached{\rn\rn\rn\rt{rxd}\rn\rt{rxf}}{Coverage 0.11}
    \end{tcolorbox}
  \end{minipage}
  \end{minipage}}
  \vspace{-4pt}
  \caption{\textbf{Qualitative examples, one video per discourse type.} Each panel shows six frames, the Kaleido video card, six points found among the real comments, and responses from the 20 that each method ranks highest. Colored squares link responses to points, and the Reached row gives the jury verdict and Coverage. (a) Only Kaleido asks about the breed, while GPT-5 reaches more points here, each phrased as a joke, and MatrAIx praises the eyes and intelligence. (b) Kaleido reaches failed attempts and gifts that were loved, while GPT-5 asks for measurements and gives tips, and MatrAIx promises to try the craft. (c) Kaleido reaches the wishes for Twilight Princess and Majora's Mask, while GPT-5 trades in Ocarina of Time in-jokes and MatrAIx repeats general excitement. (d) Kaleido and GPT-5 reach the same five points, but GPT-5 turns them into jokes and brand lists, while MatrAIx offers sympathy and shopping advice. Long responses are cut short.}
  \label{fig:supp_qual}
\end{figure*}
}

\defsuppfloat{fig:supp_ws_cases}{
\begin{figure*}[t]
  \centering
  {\small\textbf{(a) r/AmItheAsshole, calling out a father who broke the garage door opener.}}\par\vspace{3pt}
  \begin{minipage}[t]{0.243\textwidth}\vspace{0pt}
    \begin{tcolorbox}[qcard=cardvideo, title={Post}, equal height group=w0]
      \textbf{WIBTA if I called out my dad for breaking the garage door thingy} So today me and my parents were cleaning the garage and once we moved all the stuff out my dad sprayed the garage, but the garage door opener thingy got damaged/wet somehow while he was spraying\ldots{}
    \end{tcolorbox}
  \end{minipage}\hfill
  \begin{minipage}[t]{0.243\textwidth}\vspace{0pt}
    \begin{tcolorbox}[qcard=cardreal, title={Real thread, opinion clusters}, equal height group=w0]
      \rt{rxa}Agrees: No point confronting him now\qs
      \rt{rxb}Agrees: Do not make it a confrontation\qs
      \rt{rxc}Disagrees: The father should pay for it\qs
      \rt{rxd}Disagrees: The father is in the wrong
    \end{tcolorbox}
  \end{minipage}\hfill
  \begin{minipage}[t]{0.243\textwidth}\vspace{0pt}
    \begin{tcolorbox}[qcard=cardours, title={Kaleido (Ours)}, equal height group=w0]
      \rt{rxa}\rt{rxb}\rt{rxd}You are definitely the asshole for wanting to start a fight over this. It was an honest mistake while cleaning the garage together. Calling\ldots{}\qs
      \rt{rxc}NTA. It is common sense to cover electronics when spraying water nearby, and your dad was being careless by not doing so. Since his\ldots{}\qs
      \rt{rxa}\rt{rxb}Instead of calling him out, you should just have a calm conversation with your dad about it. Calling him out sounds confrontational, but a\ldots{}
      \reached{\rt{rxa}\rt{rxb}\rt{rxc}\rt{rxd}}{F1 0.69}
    \end{tcolorbox}
  \end{minipage}\hfill
  \begin{minipage}[t]{0.243\textwidth}\vspace{0pt}
    \begin{tcolorbox}[qcard=carddirect, title={Naive Prompting, Gemma-4-12B}, equal height group=w0]
      \rt{rxa}Good call on the edit. Sometimes it's better to just let the small stuff slide to keep the peace. If he's a good guy\ldots{}\qs
      \rt{rxa}\rt{rxb}Technically, NTA. It was a lapse in judgment on his part. But 'calling him out' usually implies a confrontation. If your goal was just\ldots{}\qs
      Ah, the classic 'Dad Moment.' They have a special talent for breaking things while trying to be productive. Just tell him it's his 'learning\ldots{}
      \reached{\rt{rxa}\rt{rxb}\rn\rn}{F1 0.27}
    \end{tcolorbox}
  \end{minipage}\par\vspace{6pt}

  {\small\textbf{(b) r/AskEconomics, passing a land value tax on to tenants.}}\par\vspace{3pt}
  \begin{minipage}[t]{0.243\textwidth}\vspace{0pt}
    \begin{tcolorbox}[qcard=cardvideo, title={Post}, equal height group=w1]
      \textbf{Why can't the land value tax just be passed on to tenants?} Why can't the landlords pass on the LVT to tenants through rent increases? If the landlord has enough market power because of a tense housing market this should be possible for the landlords to do.
    \end{tcolorbox}
  \end{minipage}\hfill
  \begin{minipage}[t]{0.243\textwidth}\vspace{0pt}
    \begin{tcolorbox}[qcard=cardreal, title={Real thread, opinion clusters}, equal height group=w1]
      \rt{rxa}Agrees: A land value tax raises rents\qs
      \rt{rxb}Agrees: Property taxes end up on tenants\qs
      \rt{rxc}Disagrees: A land value tax cannot raise rents\qs
      \rt{rxd}Disagrees: A tight market gives tenants the power
    \end{tcolorbox}
  \end{minipage}\hfill
  \begin{minipage}[t]{0.243\textwidth}\vspace{0pt}
    \begin{tcolorbox}[qcard=cardours, title={Kaleido (Ours)}, equal height group=w1]
      \rt{rxc}Actually, the landlord doesn't have enough market power to be able to do so. While the market is tense, high-demand areas often have high\ldots{}\qs
      \rt{rxa}\rt{rxb}\rt{rxc}The landlord can't perfectly pass on the tax because it fundamentally changes the property's value. If the tax makes the property less profitable, the\ldots{}\qs
      \rt{rxa}\rt{rxb}\rt{rxc}\rt{rxd}Exactly. If there is high market power because of a tense housing market, landlords will simply treat the LVT as a cost of doing\ldots{}
      \reached{\rt{rxa}\rt{rxb}\rt{rxc}\rt{rxd}}{F1 0.89}
    \end{tcolorbox}
  \end{minipage}\hfill
  \begin{minipage}[t]{0.243\textwidth}\vspace{0pt}
    \begin{tcolorbox}[qcard=carddirect, title={Naive Prompting, Gemma-4-12B}, equal height group=w1]
      It depends on the price elasticity of demand. In a 'tense' market, demand is inelastic (people need a roof over their heads), so landlords\ldots{}\qs
      \rt{rxc}If the goal is to prevent tenants from paying more, then LVT isn't the tool--rent control is. LVT is designed to change how land\ldots{}\qs
      \rt{rxa}They will. That's the point. LVT makes land ownership expensive. If they pass that cost to you, it just proves that land ownership is\ldots{}
      \reached{\rt{rxa}\rt{rxb}\rt{rxc}\rn}{F1 0.00}
    \end{tcolorbox}
  \end{minipage}\par\vspace{6pt}

  {\small\textbf{(c) r/PoliticalDiscussion, a minimum wage tiered by tax filing status.}}\par\vspace{3pt}
  \begin{minipage}[t]{0.243\textwidth}\vspace{0pt}
    \begin{tcolorbox}[qcard=cardvideo, title={Post}, equal height group=w2]
      \textbf{Would a tiered minimum wage work in the US?} The idea being that minimum wage is based on tax filing status; dependent makes minimum, single makes minimum+S, head of household makes minimum+H. What kind of financial vehicle would be necessary so that the employee makes\ldots{}
    \end{tcolorbox}
  \end{minipage}\hfill
  \begin{minipage}[t]{0.243\textwidth}\vspace{0pt}
    \begin{tcolorbox}[qcard=cardreal, title={Real thread, opinion clusters}, equal height group=w2]
      \rt{rxa}Agrees: Dependents' needs deserve recognition\qs
      \rt{rxb}Agrees: Young childless workers bear the cost\qs
      \rt{rxc}Disagrees: Tiers by family status are discriminatory\qs
      \rt{rxd}Disagrees: Minimum wage rules backfire on workers
    \end{tcolorbox}
  \end{minipage}\hfill
  \begin{minipage}[t]{0.243\textwidth}\vspace{0pt}
    \begin{tcolorbox}[qcard=cardours, title={Kaleido (Ours)}, equal height group=w2]
      \rt{rxd}The problem with this is that employers will just find ways to bypass the higher tiers. If a business knows a worker is eligible\ldots{}\qs
      \rt{rxc}It would be a disaster for the working poor because it ties your livelihood to your personal life. If a single parent loses their\ldots{}\qs
      \rt{rxb}\rt{rxc}Exactly. If we follow that logic, single people are being penalized for not having kids, while heads of household get a massive boost. It\ldots{}
      \reached{\rt{rxa}\rt{rxb}\rt{rxc}\rt{rxd}}{F1 0.52}
    \end{tcolorbox}
  \end{minipage}\hfill
  \begin{minipage}[t]{0.243\textwidth}\vspace{0pt}
    \begin{tcolorbox}[qcard=carddirect, title={Naive Prompting, Gemma-4-12B}, equal height group=w2]
      \rt{rxa}\rt{rxb}I actually like the spirit of this, even if the execution is tricky. It recognizes that a single person living alone has different overhead\ldots{}\qs
      \rt{rxc}This would likely run into some heavy legal hurdles regarding the Equal Protection Clause. If two people are doing the exact same job with\ldots{}\qs
      So, you want to turn every Starbucks shift into a mandatory IRS audit? Good luck with that.
      \reached{\rt{rxa}\rt{rxb}\rt{rxc}\rn}{F1 0.26}
    \end{tcolorbox}
  \end{minipage}\par\vspace{6pt}

  \vspace{-6pt}
  \caption{\textbf{Pluralistic replies on WildSCOPE.} Each panel shows a Reddit post, four opinion clusters of its real thread (two that agree with the reference opinion the judge picks and two that disagree), and three of the ten replies of each method. Colored squares mark the clusters the judge matches a reply to; the Reached line counts all ten replies, followed by the thread's F1. Naive prompting mostly stays on one side, while Kaleido also reaches the opposing views of the thread.}
  \label{fig:supp_ws_cases}
\end{figure*}
}

\defsuppfloat{fig:supp_v2r_cases}{
\begin{figure*}[t]
  \centering
  \includegraphics[width=\textwidth]{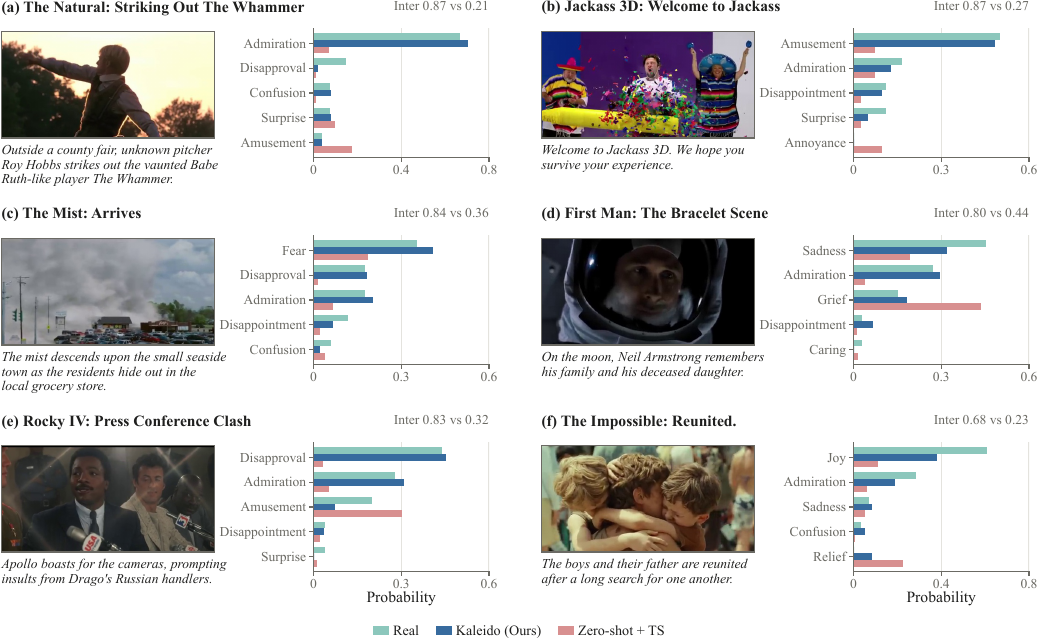}
  \vspace{-14pt}
  \caption{\textbf{More audience emotion distributions on Video2Reaction.} Each panel shows one key frame and the description of a test clip, and the real, Kaleido and zero-shot + TS probabilities of five emotions: the most common real reactions and the top emotion of zero-shot + TS. Inter gives the intersection of Kaleido and of zero-shot + TS with the real distribution (0.60 and 0.34 on average over all 2,070 test clips). Both use Gemma-4-12B.}
  \label{fig:supp_v2r_cases}
\end{figure*}
}

\defsuppfloat{fig:supp_mf_cases}{
\begin{figure*}[t]
  \centering
  \includegraphics[width=\textwidth]{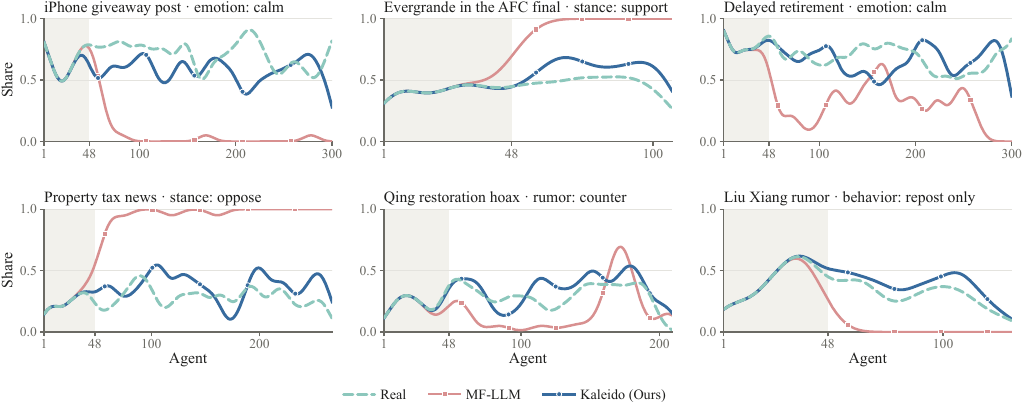}
  \vspace{-14pt}
  \caption{\textbf{More opinion dynamics on MF-LLM Weibo.} Each panel shows the share of one label among nearby agents over an event, where agents 1--48 (shaded) are real reposts. Kaleido follows the real share across sentiment, stance, rumor and behavior labels, while MF-LLM often drifts toward a single decision or drops the label entirely.}
  \label{fig:supp_mf_cases}
\end{figure*}
}

\appendix
\raggedbottom
\makeatletter
\setlength{\@dblfptop}{0pt plus 1fil}\setlength{\@dblfpsep}{28pt}\setlength{\@dblfpbot}{0pt plus 1fil}
\renewcommand{\paragraph}{\@startsection{paragraph}{4}{\z@}{5pt plus 1pt}{-1em}{\normalfont\normalsize\bfseries}}
\makeatother
\appto\normalsize{%
  \setlength{\abovedisplayskip}{5pt plus 1pt}%
  \setlength{\belowdisplayskip}{5pt plus 1pt}%
  \setlength{\abovedisplayshortskip}{2pt plus 1pt}%
  \setlength{\belowdisplayshortskip}{3pt plus 1pt}}
\normalsize

\setcounter{figure}{0}
\setcounter{table}{0}
\setcounter{equation}{0}
\renewcommand{\thefigure}{S\arabic{figure}}
\renewcommand{\thetable}{S\arabic{table}}
\renewcommand{\theequation}{S\arabic{equation}}

This supplementary material provides further details and results to support the main paper.
\Cref{supp:impl} covers the construction of OpenSocial-Bench and the implementation of Kaleido, from its models and compute to perspective map induction and population simulation.
\Cref{supp:eval} gives the evaluation protocol, how each metric is computed and a validity analysis of the metrics.
\Cref{supp:more} reports more results: Kaleido across seeds, Coverage by discourse type, all Video2Reaction metrics and WildSCOPE results by subreddit.
\Cref{supp:qual} shows qualitative examples for the main experiment and the downstream tasks.
\Cref{supp:limit} discusses limitations and future work.

\section{Implementation Details}
\label{supp:impl}

\subsection{Data Construction}
\label{supp:data}
OpenSocial-Bench is built in three steps, shown in \cref{fig:data_cleaning}.
Video collection searches TikTok, Instagram, and YouTube with the keywords and hashtags of each category and keeps non-advertising videos with enough views and comments.
Video cleaning uses Qwen3.8-27B~\cite{qwen2026qwen38} to check each video against its category, moving videos that fit another category and removing those that fit none; uncertain cases are checked by hand.
Comment cleaning has a second pass of Qwen3.8-27B to remove spam and platform-suggested replies while keeping memes and other organic repetition, since repeated jokes and phrases are part of how real audiences respond.
Each video then keeps up to 200 most-liked comments with their likes and posting times.

\suppfloat{fig:data_cleaning}

\subsection{Models and Compute}
\label{supp:models}
Kaleido is training-free and uses two released checkpoints of Gemma-4-12B~\cite{team2026gemma}, the base model and its instruction-tuned version.
The base model only continues text, sampling comments for the perspective map and writing them in the population simulation.
The instruction-tuned model serves as the agent in every instruction-following step, watching the video, building the perspective map, matching comments to readings, and playing the audiences.

All runs use four B200 GPUs, each serving one base and one instruction-tuned model.
Per video, the base model samples 2,000 comments and writes 80.

\subsection{Perspective Map Induction}
\label{supp:induction}
Each video enters as its metadata (platform, caption, posting date, and length), a Whisper large-v3-turbo~\cite{radford2023robust} transcript, and its audio.
The agent writes a synopsis of the video segment by segment from frames sampled at one per second, thinned to 60 for longer videos and encoded with 560 visual tokens each.
It then rewrites each segment with its own frames and sound, and ends with one or two sentences on the whole video.
The base model reads the video only through this synopsis and the transcript.
The agent also lists the people, shows, memes, and other outside knowledge the video takes for granted, and looks each up in Wikipedia, Urban Dictionary, and Reddit as of the posting day.

The perspective map has two layers.
\emph{Foci} are what comments are about, and \emph{readings} are how a group of commenters takes one focus, each with a comment count.
In several steps, the agent drafts the first focus list from the video alone.
It can rewatch clips, look terms up and add or remove foci, and decides when it is done.

The base model then samples comments by continuing a comment-section page that shows the synopsis and the transcript.
The five parts are sampled independently, and a filter removes page residue such as usernames and timestamps.
KPA then turns each part into readings.
The agent extracts key points and matches every comment to one, which gives each reading its comment count.

The parts are merged one at a time.
A reading with an embedding cosine of at least 0.85 to an earlier one joins it and the counts add, and a new reading is assigned to a focus.
After each part, the agent sees the largest readings that fit no focus and may add foci for them, and a new focus stays only if at least three comments fall under it.
Readings without specific content, such as emoji or vague praise, are dropped, and facility location keeps up to 200 readings that cover the rest, about 160 per video on average, each weighted by its count.

\subsection{Population Simulation}
\label{supp:simulation}
Each reading becomes a group of viewers, starting with its share of the counts.
The simulation runs for six rounds with fixed weights shared by all videos, which set how many of the 80 comments each round writes.

In each round, writers come first.
A writer's group is drawn by its share times its intent to post.
The base model writes the comment by continuing a page with the 10 exemplar videos whose real comments are closest to the group's reading, 20 comments each with their likes, followed by the target video's synopsis, transcript, and the group's focus and reading.
Exemplars come from about 2K separate videos, and only those posted before the target are used.

Readers come next.
The instruction-tuned model plays the groups in batches of 25 and sees the comments the platform shows, the 20 most-liked and the 20 newest.
For each group it answers which comments it likes and whether the group still wants to post.
A like adds the round's weight times the group's share, and the intent to post sets how likely the group is to write in the next round.
The section is read out by likes, and its first 20 comments are evaluated.

\section{Evaluation Details}
\label{supp:eval}

\subsection{Evaluation Protocol}
\label{supp:protocol}
For each video, the 40 most-liked real comments are split by alternating like rank into two halves of 20, and a section, the 20 responses a method ranks highest, is scored against each half and averaged over the two.
All text embeddings come from Qwen3-Embedding-0.6B~\cite{zhang2025qwen3}.

\subsection{Against Real Responses}
\label{supp:eval_real}
\paragraph{Distribution.}
For a section $\hat{R}$ and a real half $R$, $\text{ED} = \sqrt{\max(0, \mathcal{E})}$ with the energy distance~\cite{szekely2013energy}
\begin{equation}
\mathcal{E}(\hat{R}, R) = 2\,\mathbb{E}\|\hat{r} - r\| - \mathbb{E}\|\hat{r} - \hat{r}'\| - \mathbb{E}\|r - r'\|,
\end{equation}
where each expectation is taken over pairs of distinct comments, which keeps $\mathcal{E}$ unbiased but lets it fall slightly below zero when the two sets are close.
MAUVE~\cite{pillutla2021mauve} is computed at the corpus level instead, between the real halves of all videos and the sections of one method.
With $P$ and $Q$ the histograms of real and simulated comments over k-means clusters of their embeddings and the mixture $M_\lambda = \lambda P + (1 - \lambda) Q$ for $\lambda \in (0, 1)$, it is the area under the divergence curve $\mathcal{C}$,
\begin{equation}
\begin{aligned}
\text{MAUVE} &= \mathrm{AUC}(\mathcal{C}), \\
\mathcal{C} &= \{(e^{-\beta\,\mathrm{KL}(Q \| M_\lambda)}, e^{-\beta\,\mathrm{KL}(P \| M_\lambda)})\}_{\lambda},
\end{aligned}
\end{equation}
with a scaling constant $\beta$, averaged over the two real halves and three k-means seeds.

\paragraph{Style.}
Each comment is described by the 16 rule-based features of \cref{tab:style_features}.
For each feature $\ell$, the distance $d_\ell(\hat{R}, R)$ between a section $\hat{R}$ and a real half $R$ is the difference in rates for a binary feature and a scaled Wasserstein-1 distance for a count, and distinct-2~\cite{li2016diversity} of the whole section adds one more distance, so that
\begin{equation}
\text{Style}(\hat{R}, R) = 1 - \operatorname{mean}_\ell\, d_\ell(\hat{R}, R).
\end{equation}

\suppfloat{tab:style_features}

\paragraph{Coverage.}
Qwen3.8-27B~\cite{qwen2026qwen38} groups the 20 comments of each real half into points, each a group of comments that make the same point about the same target in the video.
Each judge then grades every point as same ($1$) if a simulated comment makes it, partial ($0.5$) if one addresses the same target with another point, and none ($0$) otherwise, where a generic comment never makes a specific point and each simulated comment serves at most one point.
With $s_p$ the median of the three grades of a point $p$ held by $n_p$ real comments,
\begin{equation}
\text{Coverage} = \textstyle\sum_p n_p s_p \,/\, \sum_p n_p,
\end{equation}
averaged over two gradings of the section, with its comments in forward and in reverse order.

\subsection{Against the Video}
\label{supp:eval_video}
CLIP ViT-B/32~\cite{radford2021learning} encodes a video $v$ as the mean of 16 uniformly sampled frames, padded rather than cropped, and a comment $r$ with its text encoder, counting a comment repeated within a section once.
For the R-Prec Gap, each comment ranks its video by similarity against nine other videos of the same category, drawn 20 times, and $Z_{\hat{R}}$ is the distribution of these ranks over the comments and draws of a section $\hat{R}$.
With $X_{\hat{R}}$ the distribution of $\cos(r, v)$ over the comments of $\hat{R}$, both gaps compare a section with a real half $R$ by the Wasserstein-1 distance,
\begin{equation}
\begin{aligned}
\text{R-Prec Gap} &= W_1(Z_{\hat{R}}, Z_R), \\
\text{CLIPScore Gap} &= W_1(X_{\hat{R}}, X_R),
\end{aligned}
\end{equation}
where the CLIPScore Gap is multiplied by 100.

\vspace{-4pt}
\subsection{Perspective Map Metrics}
\label{supp:eval_space}
\paragraph{R@0.7 and Manifold.}
The reference is the 100 most-liked real comments of a video without generic ones, and Qwen3.8-27B first rewrites every real and sampled comment as a short note of its content.
With $R$ the reference notes and $\hat{R}$ the sampled notes,
\begin{equation}
\text{R@0.7} = \Pr_{r \in R}\big[\max_{\hat{r} \in \hat{R}} \cos(r, \hat{r}) \ge 0.7\big].
\end{equation}
Manifold clusters $R$ by k-means, choosing the number of clusters by silhouette and giving each cluster the radius of its farthest member.
A cluster is reached when a sample has it as its nearest cluster and lies within its radius, and with $g(r)$ the cluster of $r$ and $\mathcal{G}_{\hat{R}}$ the reached clusters,
\begin{equation}
\text{Manifold} = \Pr_{r \in R}\big[g(r) \in \mathcal{G}_{\hat{R}}\big].
\end{equation}

\paragraph{Focus JSD and Reading JSD.}
Qwen3.8-27B lists the foci of each video from a summary of the video and its whole comment section, and labels every real and sampled comment, mixed in batches, with a focus, or none if generic, and a positive, negative or no stance.
Leaving out generic comments, Focus JSD is $\mathrm{JS}(P, Q)$, the base-2 Jensen--Shannon divergence between the real and sampled shares of foci, and
\begin{equation}
\text{Reading JSD} = \textstyle\sum_{f \in \mathcal{F}_Q} \tilde{P}(f)\, \mathrm{JS}(P_f, Q_f),
\end{equation}
where $P_f$ and $Q_f$ are the stance shares within focus $f$, $\mathcal{F}_Q$ holds the foci the samples contain, and $\tilde{P}$ renormalizes $P$ over these foci.

\subsection{Validity Analysis}
\label{supp:validity}
To show that the metrics can be trusted, we analyze them from three angles with the 12 systems of Table~2 of the main paper on all 1,000 videos: whether each metric penalizes corrupted sections, whether it separates systems reliably, and whether the metrics measure different aspects of a section.

\paragraph{Controlled perturbation.}
We start from one real half scored against the other and replace 0, 5, 10, 15 or all 20 of its comments, at fixed random positions, by one of three corruptions.
Other takes real comments of another video of the same category, which read like real viewers but miss the video.
Generic takes a fixed list of 20 comments with no content tied to any video, such as ``wow'' or ``so good''.
Echo takes fragments of the video's own caption and hashtags, which mention the video but add nothing to it.
In \cref{fig:dose}, 17 of the 18 curves move monotonically in the expected direction.
The exception is MAUVE under Other, which stays near 0.90 because it pools comments over the corpus and cannot tell which video a comment belongs to, so the per-video metrics catch what MAUVE misses.
Style responds to Generic and Echo but little to Other, since it only checks how comments are written.
The two video gaps rise steadily under all three corruptions, since each corruption moves the comments away from how real viewers relate to the video.

\suppfloat{fig:dose}

\paragraph{Discriminability and reliability.}
For each of the 66 pairs of the 12 systems, a paired $t$-test over videos checks whether a metric tells the two systems apart, and a larger $|t|$ means a clearer separation.
To check whether the ranking of systems holds, we score all systems against each real half separately and compare the two rankings by Kendall $\tau$, where $\tau = 1$ means the same ranking.
Each per-video metric separates 88 to 98\% of the pairs at $|t| > 1.97$, about $p < 0.05$, and every metric keeps its ranking with $\tau \ge 0.94$ (\cref{tab:discrim}).

\suppfloat{tab:discrim}

\paragraph{Correlation between metrics.}
Within each system, we correlate the per-video scores of every pair of metrics after removing the system's mean, so that the correlation shows whether two metrics agree on the same videos rather than on which systems are good.
All correlations are at most 0.37 in \cref{fig:metric_corr}, and Coverage and Style are almost unrelated at 0.03, so each metric captures a different aspect of a section.

\suppfloat{fig:metric_corr}

\section{More Results}
\label{supp:more}

\subsection{Generalization Across Seeds}
\label{supp:seed}
To test whether the results of Kaleido hold beyond a single run, we rerun the pipeline with seeds 1 and 42 besides seed 0 and score the three runs on the 992 videos all of them complete.
\Cref{tab:seed} reports each run and the standard deviation over the seeds.
The standard deviation is at most 0.002 on ED, Style and Coverage and at most 0.016 on every metric, and neither seed differs significantly from seed 0 in a paired test over videos, so Kaleido is stable across seeds.

\suppfloat{tab:seed}

\subsection{Coverage by Discourse Type}
\label{supp:type}
To further analyze Coverage, we split it by the four discourse types in \cref{tab:type}.
Almost every model ranks the types in the same order, from Event-driven, the lowest, through Informational and Expressive to Opinion, the highest, and only the weakest model, Qwen2.5-Omni-7B, differs.
Scoring one half of the real comments against the other ranks the types differently, so this order comes from the models rather than from the comments alone.
An opinion video states a claim that viewers agree or disagree with, which a model can anticipate from the video, while an event-driven video draws on what viewers already know about the people and events involved, such as rival products or a singer's older songs.
Current models therefore remain weakest on event-driven videos, where much of the audience reacts to background knowledge that the video itself does not show.

\suppfloat{tab:type}

\subsection{Video2Reaction with All Metrics}
\label{supp:v2r}
We report all eleven Video2Reaction metrics in \cref{tab:v2r_full}, with zero-shot prompting both with and without temperature scaling (TS).
Kaleido is best on every metric except KL with both backbones, because KL punishes emotions that the simulation never produces.
TS improves the distribution metrics of zero-shot prompting but leaves MRR and F1@$k$ unchanged, since rescaling the probabilities preserves the emotion ranking.

\suppfloat{tab:v2r_full}

\subsection{WildSCOPE by Subreddit}
\label{supp:ws_sub}
We break the WildSCOPE results down by subreddit in \cref{tab:ws_sub}, from personal disputes to economics and politics.
Kaleido has the highest F1 on all three subreddits and raises it over naive prompting by 0.07 to 0.08 on each, mostly through precision.
Its lead over the reported models is largest on r/AskEconomics and r/PoliticalDiscussion.

\suppfloat{tab:ws_sub}

\section{Qualitative Examples}
\label{supp:qual}

We provide qualitative examples for comment-section simulation and the three downstream tasks.
\Cref{fig:supp_qual} shows one OpenSocial-Bench video from each discourse type, with the points found among the real comments and the responses of Kaleido, GPT-5, and MatrAIx.
\Cref{fig:supp_ws_cases,fig:supp_v2r_cases,fig:supp_mf_cases} add cases from \mbox{WildSCOPE}, Video2Reaction and MF-LLM Weibo, where \mbox{Kaleido} is compared with the baseline of each task.

\section{Limitations and Future Work}
\label{supp:limit}

OpenSocial-Bench evaluates the top comments of a section, since they are the part that most viewers see.
It therefore does not cover how a section forms over time or how reply threads grow under each comment, although the dataset records the posting time and likes of every comment.
Population simulation likewise does not model the full feedback dynamics of a real platform.
Event-driven videos remain the hardest type for almost every model (\cref{tab:type}), because many viewers react to people and events the video does not show.
A natural next step is to have LLMs use such knowledge as of the posting date, not merely access it.

\clearpage

\suppfloat{fig:supp_qual_ab}

\suppfloat{fig:supp_qual}

\suppfloat{fig:supp_ws_cases}

\suppfloat{fig:supp_v2r_cases}

\suppfloat{fig:supp_mf_cases}

\clearpage\twocolumn

\end{document}